\documentclass{article}
\PassOptionsToPackage{hyphens}{url}
\usepackage[T1]{fontenc}
\usepackage[utf8]{inputenc}
\usepackage{microtype}
\usepackage{graphicx}
\usepackage{booktabs}
\usepackage{array}
\usepackage{hyperref}
\usepackage{xcolor}

\usepackage[preprint]{icml2026}
\usepackage{algorithm}
\usepackage{algorithmic}
\renewcommand{\algorithmiccomment}[1]{\hfill$\triangleright$~#1}
\hypersetup{pdfsubject={}}
\usepackage{amsmath,amssymb}
\usepackage{tikz}
\usetikzlibrary{arrows.meta,positioning}
\usepackage{CJKutf8}
\usepackage[capitalize]{cleveref}

\newcommand{\dJ}{d_{J}}
\newcommand{\unit}{\operatorname{unit}}
\newcommand{\zh}[1]{\begin{CJK}{UTF8}{gbsn}#1\end{CJK}}
\newcommand{\ja}[1]{\begin{CJK}{UTF8}{min}#1\end{CJK}}

\icmltitlerunning{A Brief Write Induces Sustained Reasoning}

\begin{document}
\raggedbottom

\twocolumn[
\icmltitle{A Brief Write Induces Sustained Reasoning:\\ Jacobian Steering of Reasoning Modes}

\begin{icmlauthorlist}
\icmlauthor{Yicun Wu}{rutgers}
\icmlauthor{Tianyang Gu}{ty}
\icmlauthor{Shuren Xia}{rutgers}
\icmlauthor{Jorge Ortiz}{rutgers}
\end{icmlauthorlist}

\icmlaffiliation{rutgers}{Rutgers University, New Brunswick, NJ, USA}
\icmlaffiliation{ty}{Independent Researcher}
\icmlcorrespondingauthor{Yicun Wu}{yw.oscar@rutgers.edu}

\icmlkeywords{activation steering, reasoning models, interpretability, Jacobian lens}

\vskip 0.3in
]

\printAffiliationsAndNotice{}

\begin{abstract}
We show that a brief activation intervention at one transformer layer can induce sustained reasoning behavior in Qwen3 models configured for non-thinking generation. Jacobian steering fits the hidden-state difference between thinking and non-thinking modes with 25 token-associated directions from a pretrained Jacobian lens and applies the intervention during the first 9--33 decoding steps, after which the models continue to produce extended reasoning traces. On 362 OlympiadBench problems selected independently of model performance, the intervention raises accuracy from 60.9\% to 80.8\% on Qwen3-14B and from 58.5\% to 70.1\% on Qwen3-8B in pre-specified three-seed runs. On held-out rescue problems selected because non-thinking fails and thinking succeeds, it raises accuracy from 9.4\% to 70.0\% on Qwen3-8B (56.7\% under the whole-output rule fixed before the run) and from 6.7\% to 74.2\% on Qwen3-14B; after 512 generated tokens, 93\% and 96\% of these outputs still contain at least three self-check markers such as ``Wait'' or ``Let me check'', against 1\% and 3\% without the intervention. A pre-specified Qwen3-8B confirmation on new problems repeats the gain (8.4\% to 39.8\% on non-thinking failures and 13.7\% to 42.8\% on recent competition problems). On Qwen3-8B, the four readable J-lens vectors, whose tokens express reasoning or self-talk, match the accuracy of the full intervention, while the other 21 contribute substantially less. The decomposition thus identifies, on Qwen3-8B, a token-labeled and causally effective part of a reasoning-mode intervention.
\end{abstract}

\section{Introduction}
\label{sec:intro}

Hybrid models such as Qwen3~\citep{qwen3} expose thinking and non-thinking modes, while models such as gpt-oss~\citep{gptoss} expose reasoning-effort settings. These interfaces control reasoning through templates or system settings. We ask whether a brief intervention in one internal state can induce sustained reasoning behavior and expose the components responsible for the change.

On Qwen3-8B and Qwen3-14B configured for non-thinking generation, we add one direction at a single residual-stream layer during the first $w = 9$--$33$ decoding steps. The write then stops, while the models continue to produce extended reasoning-style traces and improve task accuracy. Continuous intervention is therefore unnecessary in these experiments. The primary question is reasoning-mode control, so we evaluate accuracy and generated tokens separately.

We first evaluate 362 OlympiadBench problems with integer answers, selected by answer format independently of Qwen3-14B's performance. Accuracy rises from 60.9\% to 80.8\% (\cref{sec:olympiad}). This result tests the write beyond \emph{rescue items}, which are selected because non-thinking fails and thinking succeeds. On those selected items, accuracy rises from 9.4\% to 70.0\% on Qwen3-8B and from 6.7\% to 74.2\% on Qwen3-14B (\cref{sec:confirm}).

We form the thinking/non-thinking \emph{contrast}, the mean hidden-state difference between replies to the same prompts. The Jacobian lens of \citet{gurnee2026} provides one token-associated \emph{J-lens vector} per vocabulary token. A sparse nonnegative fit of 25 vectors gives the contrast's \emph{J-space component}. We call writing this fit \emph{Jacobian steering}. On Qwen3-8B, a jointly written four-vector subset whose tokens express reasoning or self-talk matches the full intervention, while the other 21 vectors contribute substantially less. These interventions identify interpretable, causally effective components.

Across other models, contrast writes give large gains on five further models from four families and a smaller gain on Gemma-4-12B-it, while gains on three newer Qwen models with long non-thinking solutions are not significant (\cref{sec:breadth}). On gpt-oss-20b, which has effort settings instead of a thinking switch, a contrast write over the first 2{,}048 steps moves low effort toward medium (\cref{sec:gptoss}).

Our contributions are as follows.
\begin{enumerate}
  \item \textbf{Brief localized interventions can induce sustained reasoning behavior.} On Qwen3-8B and Qwen3-14B, the contrast or its J-space component, written at one layer for 9--33 decoding steps, produces longer reasoning-style traces and improves task accuracy after the write ends. Equal-norm random J-lens vectors and random directions do not reproduce it (\cref{sec:confirm}).
  \item \textbf{The effect extends beyond performance-selected rescue problems.} On the 362-problem OlympiadBench evaluation selected independently of model performance, Qwen3-14B improves from 60.9\% to 80.8\% and Qwen3-8B from 58.5\% to 70.1\% (\cref{sec:olympiad}).
  \item \textbf{Interpretable components causally influence the intervention.} On Qwen3-8B, the jointly written four-vector readable subset matches the full 25-vector J-space component on two sets of seeds, in the pre-specified run, and on one of two sets of 90 new hard problems. The other 21 vectors contribute substantially less (\cref{sec:tokens-carry}).
\end{enumerate}

\section{Related Work}
\label{sec:related}

\paragraph{Jacobian lenses.} The lens, its J-lens vectors, J-space, and sparse nonnegative decomposition are due to \citet{gurnee2026}; we apply them to a
behavioral mode contrast and test the decomposition causally. The logit lens \citep{logitlens} and tuned lens \citep{tunedlens} read
intermediate predictions, and \citet{powersteering} steer with singular vectors of layer-to-layer Jacobians; our Jacobian is the lens
map to vocabulary directions, used to name and select the direction.

\paragraph{Steering reasoning.} Activation addition \citep{actadd,caa}, representation engineering \citep{repe}, inference-time
intervention \citep{iti}, and feedback-controlled steering \citep{feedbacksteering} control behavior through activations. For
reasoning, contrast vectors move instruction-tuned models toward chain-of-thought (chain-of-thought minus direct prompts, written at
every step or once on the prompt; \citealp{zhangviteri}) or toward long chains of thought (long minus vanilla chains at the first token, plus a retrieved per-question vector; \citealp{glore}), and amplifying a few late-layer activations while inserting ``wait'' tokens elicits long chains of
thought without training \citep{zhao2025activation}. \citet{he2026} write one or a few sparse-autoencoder features, selected with a chain-of-thought versus direct-prompt
contrast, at the first generation step, and elicit multi-step reasoning, also under Qwen3's non-thinking switch (Qwen3 up to 4B; GSM8K,
GPQA-Diamond, and a BBH task). \citet{liu2026leakage}, as an audit tool, write the thinking-minus-non-thinking contrast,
estimated on the evaluation problems, at every generated token. Inside thinking models, steering targets behaviors such as backtracking
\citep{venhoff2025} or length \citep{asc}, and closed-loop methods adapt the write during generation \citep{sophia,thinkingspeed}; in base models, reasoning-behavior vectors
fired by a classifier of when the thinking model uses them recover much of the gap to RL-trained thinking models \citep{venhoff2026base}.
We fit this contrast on non-evaluation prompts, write its 25-vector J-space component over a fixed
window of opening decoding steps, evaluate competition mathematics up to Qwen3-14B, and test the jointly written readable subset against
the other vectors, other J-lens vectors with the same coefficients and norm, and random-vector and unembedding dictionaries; a per-token controller did not
help (\cref{sec:needs}).

\paragraph{Opening cues and thinking budgets.} In Qwen3, an opening ``Okay'' restores thinking-mode accuracy when no think block
precedes it and yields intermediate reasoning after an empty one \citep{midthink}; such cues trace to training data, and fixing them elicits reasoning from base models \citep{wangcue2026},
whose gap to reasoning models concentrates on a few early decision tokens \citep{earlydecision}; branching only at the first decoded token uncovers chain-of-thought paths \citep{cotdecoding}. Budget forcing \citep{s1},
budget-aware decoding \citep{budgetguidance}, and activation methods that shorten or pace thinking
\citep{seal,manifoldsteering,thinkingspeed} act on an already-thinking model, and \citet{nothinking} use reasoning models without thinking; we raise a non-thinking model toward thinking and compare with budgeted thinking.

\section{Jacobian steering}
\label{sec:method}

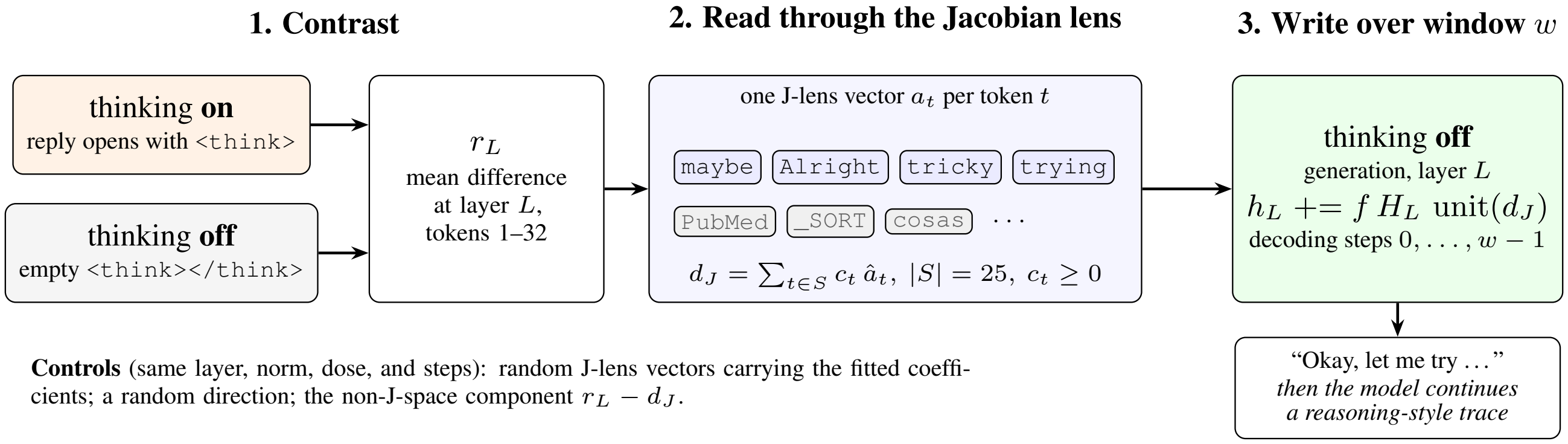
\begin{figure*}[t]
\centering
\resizebox{\textwidth}{!}{%
\begin{tikzpicture}[
  font=\small,
  box/.style={draw, rounded corners=3pt, align=center, inner sep=4pt, fill=#1},
  box/.default=white,
  stephead/.style={font=\small\bfseries, anchor=south},
  arr/.style={-{Stealth[length=5pt]}, thick},
  tok/.style={draw, rounded corners=2pt, inner sep=2pt, font=\scriptsize\ttfamily, fill=blue!8},
  junk/.style={draw, rounded corners=2pt, inner sep=2pt, font=\scriptsize\ttfamily, fill=gray!12, text=gray!70!black},
]
\node[box=orange!10, minimum width=2.9cm, minimum height=1.0cm] (on) at (0,0.65) {thinking \textbf{on}\\[-1pt]\scriptsize reply opens with \texttt{<think>}};
\node[box=gray!8, minimum width=2.9cm, minimum height=1.0cm] (off) at (0,-0.65) {thinking \textbf{off}\\[-1pt]\scriptsize empty \texttt{<think></think>}};
\node[box, font=\scriptsize, text width=2.1cm, minimum height=2.3cm] (r) at (3.3,0) {{\small $r_L$}\\[2pt] mean difference\\ at layer $L$,\\ tokens 1--32};
\draw[arr] (on.east) -- (on.east -| r.west);
\draw[arr] (off.east) -- (off.east -| r.west);
\node[stephead] at (1.65,1.45) {1. Contrast};

\node[box=blue!4, minimum width=5.0cm, minimum height=2.3cm] (lens) at (7.45,0) {};
\node[font=\scriptsize, anchor=north] at (lens.north) {one J-lens vector $a_t$ per token $t$};
\node[tok, anchor=west] (t1) at (5.2,0.22) {maybe};
\node[tok, right=3pt of t1] (t2) {Alright};
\node[tok, right=3pt of t2] (t3) {tricky};
\node[tok, right=3pt of t3] (t4) {trying};
\node[junk, anchor=west] (t5) at (5.2,-0.33) {PubMed};
\node[junk, right=3pt of t5] (t6) {\_SORT};
\node[junk, right=3pt of t6] (t7) {cosas};
\node[font=\scriptsize, right=2pt of t7] {$\cdots$};
\node[font=\scriptsize, anchor=south] at (lens.south) {$\dJ=\sum_{t\in S} c_t\,\hat a_t,\ |S|=25,\ c_t\ge 0$};
\draw[arr] (r.east) -- (lens.west);
\node[stephead] at (7.45,1.45) {2. Read through the Jacobian lens};

\node[box=green!8, minimum width=3.3cm, minimum height=2.3cm] (gen) at (12.55,0) {thinking \textbf{off}\\[-1pt]\scriptsize generation, layer $L$\\[1pt]
  $h_L \mathrel{+}= f\,H_L\,\unit(\dJ)$\\[-1pt]\scriptsize decoding steps $0, \dots, w-1$};
\draw[arr] (lens.east) -- (gen.west);
\node[stephead] at (12.55,1.45) {3. Write over window $w$};
\node[box, font=\scriptsize, minimum width=3.3cm, anchor=north] (out) at (12.55,-1.5)
  {``Okay, let me try \ldots''\\ \textit{then the model continues}\\[-1pt] \textit{a reasoning-style trace}};
\draw[arr] (gen.south) -- (out.north);

\node[font=\scriptsize, align=left, anchor=north west, text width=9.5cm] at (-1.45,-1.6)
  {\textbf{Controls} (same layer, norm, dose, and steps): random J-lens vectors carrying the fitted coefficients;
   a random direction; the non-J-space component $r_L-\dJ$.};
\end{tikzpicture}}
\caption{Jacobian steering. (1) The mean residual difference between thinking-on and thinking-off replies to the same prompts over the
first 32 reply tokens at layer $L$. (2) Its J-space component, a sparse nonnegative fit on J-lens vectors. Each vector corresponds to one vocabulary token, so the fitted
direction can be read and edited (blue: readable tokens, i.e., reasoning or self-talk words; gray: other tokens; examples from Qwen3-14B, layer 28). (3) Written at a
fixed dose into the residual stream over decoding steps $0, \dots, w-1$ of non-thinking generation ($w = 9$--$33$ opening steps on
Qwen3), the fitted direction induces extended reasoning-style generation.}
\label{fig:schematic}
\end{figure*}

Jacobian steering writes $\dJ$, the fitted J-space component of the contrast $r_L$ (a nonnegative weighted sum of
J-lens vectors), into the residual stream at layer $L$ over a window of $w$ decoding steps of non-thinking generation ($t = 0, \dots, w-1$, where
step $0$ is the last prompt position; \cref{fig:schematic}; \cref{alg:jsteer} gives the nonnegative pursuit procedure). The contrast write, which writes $r_L$ itself, is the dense alternative and the write used where the lens was not. Throughout, \emph{layer $L$} is the residual stream at the output of transformer block $L$ (0-indexed); the
contrast is measured, the lens is applied, and the write is made at this same point.

\begin{algorithm}[t]
\caption{Jacobian steering (nonnegative pursuit)}
\label{alg:jsteer}
\begin{algorithmic}[1]
\REQUIRE fit prompts $x_1, \dots, x_P$; layer $L$; lens Jacobian $J_L$; unembedding $\tilde W_U$; eligible tokens $E$; dose $f$;
window $w$; reply tokens $n = 32$; vectors $k = 25$
\ENSURE J-space component $\dJ$ (tokens $S$ with weights $c$); steered generation
\item[] \textit{Contrast between the two modes}
\FOR{$p = 1, \dots, P$}
\STATE $m_p^{\mathrm{on}} \leftarrow$ mean layer-$L$ state over tokens $1, \dots, n$ of a thinking reply to $x_p$
\STATE $m_p^{\mathrm{off}} \leftarrow$ the same for a non-thinking reply
\ENDFOR
\STATE $r \leftarrow \frac{1}{P} \sum_p (m_p^{\mathrm{on}} - m_p^{\mathrm{off}})$
\STATE $H_L \leftarrow$ median $\lVert h_L \rVert$ over the non-thinking states of line 3
\item[] \textit{Sparse fit on J-lens vectors}
\STATE $\hat a_t \leftarrow \unit\bigl(J_L^{\top} (\tilde W_U[t] - \bar{\tilde W}_{U,E})\bigr)$ for each $t \in E$
\STATE $S \leftarrow \emptyset$; \quad $\rho \leftarrow r$
\FOR{$i = 1, \dots, k$}
\STATE $S \leftarrow S \cup \{\arg\max_{t \notin S} \langle \hat a_t, \rho \rangle\}$ \COMMENT{best match to $\rho$}
\STATE $c \leftarrow \arg\min_{c \ge 0} \lVert r - \sum_{t \in S} c_t \hat a_t \rVert$ \COMMENT{refit all weights}
\STATE $\rho \leftarrow r - \sum_{t \in S} c_t \hat a_t$
\ENDFOR
\STATE $\dJ \leftarrow \sum_{t \in S} c_t \hat a_t$
\item[] \textit{Write}
\STATE generate without thinking; on decoding steps $0, \dots, w-1$, add $f \cdot H_L \cdot \unit(\dJ)$ to the layer-$L$ state at the current position
\end{algorithmic}
\end{algorithm}

\paragraph{Contrast.} For each of a small set of $P$ fit prompts, we sample a reply in each mode, teacher-force it, and average
the layer-$L$ states at the positions of reply tokens 1--32 (where the thinking-mode reply starts with \texttt{<think>}).
The contrast $r_L$ is the mean over prompts of the thinking-on minus thinking-off average; its sparse lens fit is $\dJ$ (\mbox{\cref{app:layer}} explains the 32 tokens and the layers).
With $h_L$ the layer-$L$ residual state, $H_L$ is the median $\lVert h_L\rVert$ over the non-thinking states at reply tokens 1--32 of
the fit prompts.
The windows of the two modes also differ in template tokens: the first two tokens of a thinking reply are \texttt{<think>} and a
newline, which shift its content by two positions, and a non-thinking prompt ends with an empty think block. Excluding the corresponding
J-lens vectors from the eligible vocabulary prevents the sparse fit from assigning the template contribution to those vectors; it does
not remove the template contribution from $r_L$.

\paragraph{Project.} The pretrained Jacobian lens \citep{gurnee2026} approximates the map from layer-$L$ residual states to the
final-layer state by a linear matrix $J_L$ (primer in \cref{app:primer}). The \emph{J-lens vector} for token $t$ is $a_t = J_L^{\top}\bigl(\tilde W_U[t] - \bar{\tilde W}_{U,E}\bigr)$: the effective
unembedding row ($\tilde W_U = W_U \operatorname{diag}(g)$, with the final RMSNorm gain $g$ folded in), centered on its mean over an
eligible vocabulary $E$, and pulled back through $J_L^{\top}$. The set $E$ excludes special and chat-template tokens, the thinking
delimiters, answer-marker pieces, and undecodable byte pieces; vectors with very small centered norm are dropped (\cref{app:details}). With unit vectors
$\hat a_t = a_t/\lVert a_t\rVert$, we approximate the contrast's J-space component by $\dJ = \sum_{t \in S} c_t \hat a_t$ with $c_t \ge 0$ and $|S| = k = 25$, found by greedy nonnegative pursuit \citep{nnomp} over all
remaining vectors (\citealp{gurnee2026} use gradient pursuit): each step adds the vector most positively correlated with the current
residual $\rho$ and refits nonnegative least squares on the support $S$. The \emph{non-J-space component} is $r_L - \dJ$. We \emph{read} a direction $v$ by ranking tokens
$t \in E$ by $\tilde W_U[t]\cdot\unit(J_L v)$; its top tokens are its \emph{readout}.

\paragraph{Write.} During non-thinking generation, we add $f \cdot H_L \cdot \unit(\dJ)$ (or $f \cdot H_L \cdot \unit(r_L)$) to the residual stream at layer $L$ at the
current position on decoding steps $0$ to $w-1$, where step $0$ is the last prompt position (the state that predicts the first
generated token). Earlier prompt positions are untouched, and the written states enter the key--value cache; $f$ is the \emph{dose}. The window is
$w = 33$ on Qwen3-14B and $w = 9$ on Qwen3-8B (contrast write: 33), Qwen3-4B, Qwen3-0.6B, Qwen3-1.7B, SmolLM3-3B, Nemotron-Nano-8B, Gemma-4-12B-it, and Qwen3.5-4B, chosen on
development items (\cref{app:window,app:breadth,app:gemma,app:qwen35}), and on Qwen3.6-27B, fixed before its sweep, whereas gpt-oss-20b, R1-Distill-Qwen-7B, and Qwen3.5-9B use
$w = 2{,}048$.

\paragraph{Controls.} Each selected $\dJ$ write is paired with two controls at the same layer, window, and norm, in the same batch:
\emph{random J-lens vectors}, random eligible J-lens vectors carrying the fitted coefficients in permuted order, and the \emph{random direction}, a random Gaussian direction. Contrast writes on gpt-oss-20b, the breadth models, and in
the replication are paired with a random direction.

\paragraph{Settings.} \Cref{tab:settings} lists the main writes. On gpt-oss-20b (``Reasoning: low'' vs.\ ``Reasoning: high''),
the main write is a contrast write and tests reasoning-state control in a second model family; its lens tests use
300-vector \emph{signed fits} (orthogonal matching pursuit; \citealp{omp}) outside J-space, unlike
\cref{alg:jsteer}'s nonnegative fit (\cref{app:gptoss-lens}).

\begin{table}[t]
\centering
\footnotesize
\setlength{\tabcolsep}{1.5pt}
\caption{Settings of the main writes. The write adds $f \cdot H_L \cdot \unit(v)$ at layer $L$ on the listed decoding steps;
$H_L$ is the median non-thinking norm at reply tokens 1--32 of the fit prompts (\cref{app:details}). The 14B $\dJ$ is also the OlympiadBench write. $^{a}$Each part at its size inside
$\dJ$ ($f$ times its norm share, 0.78 and 0.77). $^{b}$Over the 891 prompts. $^{c}$Fits of the 891-prompt contrast (\cref{app:gptoss-lens}). $^{d}$Also written at the $\dJ$ row's $L$, $H_L$, and steps.}
\label{tab:settings}
\begin{tabular}{@{}lrrrrr@{}}
\toprule
Write & Fit prompts & $L$ & $f$ & $H_L$ & Steps \\
\midrule
14B $\dJ$ & 19 & 17 & 1.6 & 107.3 & 0--32 \\
14B contrast$^{d}$ & 19 & 28 & 0.8 & 360.9 & 0--32 \\
8B $\dJ$ & 891 & 15 & 1.6 & 73.95 & 0--8 \\
8B readable (4) / other (21)$^{a}$ & 891 & 15 & 1.6 & 73.95 & 0--8 \\
8B contrast$^{d}$ & 891 & 25 & 0.8 & 295.92 & 0--32 \\
gpt-oss contrast & 48 & 17 & 0.2 & 5{,}739$^{b}$ & 0--2{,}047 \\
gpt-oss signed fits$^{c}$ & 891 & 17 & 0.2 & 5{,}739$^{b}$ & 0--2{,}047 \\
\bottomrule
\end{tabular}
\end{table}

\section{Experimental setup}
\label{sec:setup}

\paragraph{Models and lenses.} We evaluate Qwen3-4B, Qwen3-8B, and Qwen3-14B \citep{qwen3} in bf16 with Neuronpedia's public Jacobian lenses
\citep{gurnee2026}; gpt-oss-20b \citep{gptoss}, a mixture-of-experts model (24 layers, width 2{,}880) whose reasoning effort is set in
its system prompt; and nine further models: five \emph{breadth models} (Qwen3-0.6B, Qwen3-1.7B, SmolLM3-3B \citep{smollm3},
DeepSeek-R1-Distill-Qwen-7B \citep{deepseekr1}, Nemotron-Nano-8B \citep{llamanemotron}), Gemma-4-12B-it \citep{gemma4}, and three newer Qwen models (Qwen3.5-4B, Qwen3.5-9B with the lens
of \citealp{q35lens}, and Qwen3.6-27B).

\paragraph{Items.} \emph{Rescue items} are problems that the non-thinking mode (low effort on gpt-oss) fails in a screen (four attempts) and the thinking mode solves, unless stated otherwise; \emph{guard items} are problems the non-thinking mode solves, used to check that the write does not lower accuracy on problems the model already solves. Settings
were chosen on development items. An item set is \emph{held-out} for a write if it was used neither to fit the write's direction nor to
choose its layer, dose, or window, and \emph{untouched} if, in addition, its only earlier use with that model was the screen; the
primary confirmation sets are untouched. \emph{Fresh} problems are new to the model at their screen, and \emph{fresh seeds} are new for
that model and item set. Qwen3-14B was developed on 19 and then 43
GSM8K \citep{gsm8k} and BIG-Bench Hard (BBH; \citealp{bbh}) items and confirmed on 90 untouched items (60 rescue, 58 of them
MATH \citep{math} level 4--5; 30 guard). Qwen3-8B was
confirmed on 90 untouched MATH level 4--5 items (60 rescue, 30 guard), which later experiments reuse (seeds: \cref{tab:itemsets}); two
further sets of 90 \emph{fresh problems}, MATH level 4--5 training problems selected only because the
non-thinking mode failed all two (first set) or four (second set) screen samples, test the readable vectors and compare the lens with
other dictionaries. Qwen3-4B uses 81 held-out MATH items and one such set of 90 fresh problems (four samples). Unselected benchmarks (MATH,
MMLU-Pro \citep{mmlupro}, BBH, ARC-Challenge \citep{arc}, and GSM8K) are sampled without using the evaluated Qwen model's performance.
The OlympiadBench \citep{olympiadbench} evaluation is restricted to problems with integer answers, independently of model performance.
The AIME problems from the American Invitational Mathematics Examination use hard and guard labels assigned by a different model.
\Cref{tab:itemsets,tab:sources} list the item sets, selection procedures, seeds, and sources.

\paragraph{Generation.} Qwen3 samples with its recommended thinking-mode settings in both modes (temperature 0.6, top-$p$ 0.95, top-$k$ 20; its non-thinking settings do not raise unsteered Qwen3-8B's rescue rate, \cref{app:replay}) and gpt-oss at
temperature 1.0. All generations of a given item and seed, steered or not, share the sampler seed and, where possible, the batch. Qwen3 generations longer
than 2{,}048 tokens (4B, 8B) or 4{,}096 tokens (14B) are finished in vLLM \citep{vllm} from the exact token prefix without the write, so steered token counts are lower bounds (\cref{app:details}).
The main Qwen3-8B results stop a generation as degenerate only on a repetition loop (the \emph{loop rule}, applied to every output); the confirmation first used a stricter \emph{whole-output rule} that also cut long correct reasoning (\cref{app:details}).

\paragraph{Dose.} Unless stated otherwise, $f$ multiplies $H_L$ (\cref{sec:method}). Replication doses instead use the median norm at
the last prompt position; \cref{app:replication} converts them.

\paragraph{Scoring and statistics.} Answers are extracted from the final-answer line or the final boxed expression and scored by a
rule-based matcher; the Qwen3-14B studies used a stricter matcher; solved rescue items in confirmation runs were checked by hand (all, or 20 per write). Re-scored with the Qwen3-8B matcher, all 23
Qwen3-14B primary comparisons keep sign and significance; under the stricter one, 2 of 24 Qwen3-8B and 4B ones change, and under a more lenient one none (\cref{app:details}). \emph{Rescue} and \emph{guard
accuracy} are the shares of those items solved, averaged over seeds; a \emph{gain} is a difference in rescue accuracy, in points;
\emph{gap closed} is the gain divided by the thinking$-$non-thinking difference; \emph{median tokens} count every generated token,
thinking included. Comparisons are paired sign-flip tests on per-item seed means, with item-bootstrap 95\% intervals and Holm
correction \citep{holm} per family; gpt-oss-20b effort comparisons use the exact McNemar test \citep{mcnemar}.

\section{Results}
\label{sec:experiments}

\subsection{Brief activation writes and sustained reasoning behavior}
\label{sec:confirm}
On Qwen3-14B development (fit) items, the J-space component $\dJ$ (25 vectors; 22\% of the
contrast's squared norm), written at layer 28 at the same norm, solved 30 of 57 item--seed runs (19 items $\times$ 3 seeds), compared with 12 for the non-J-space component $r_{28} - \dJ$, 7 for random J-lens vectors, and 5 for the non-thinking model ($+0.40$ over random J-lens vectors and $+0.32$ over the non-J-space component, both $p = 0.004$).

\begin{table*}[t]
\centering
\small
\setlength{\tabcolsep}{4pt}
\caption{Confirmation on untouched items (60 rescue + 30 guard per model; settings in \cref{tab:settings}). Tokens: median on rescue
items. Self-check: share of rescue outputs that are non-degenerate and contain at least three self-check markers (``Wait'', ``Hmm'', ``Let me check'',
``Alternatively'', ``double-check'') after generated token 512. $\dJ$ beats random J-lens vectors and the random direction by $+0.522$ to $+0.575$ on both models (all Holm $p < 10^{-4}$;
\cref{app:confirm}). Qwen3-8B uses the loop rule (under the whole-output rule fixed before the run, $\dJ$ solves 0.567; \cref{app:confirm}); its thinking reference has two seeds. --: not in this run.}
\label{tab:main}
\begin{tabular}{lrrrrrrrr}
\toprule
& \multicolumn{4}{c}{Qwen3-14B (2 seeds)} & \multicolumn{4}{c}{Qwen3-8B (3 seeds)} \\
\cmidrule(lr){2-5}\cmidrule(lr){6-9}
& Rescue & Guard & Tokens & Self-check & Rescue & Guard & Tokens & Self-check \\
\midrule
Non-thinking & .067 & .950 & 1{,}552 & .033 & .094 & .956 & 1{,}322 & .006 \\
$\dJ$ write & \textbf{.742} & .950 & 5{,}901 & .958 & \textbf{.700} & .944 & 5{,}067 & .928 \\
Non-J-space $r_L - \dJ$ & -- & -- & -- & -- & .383 & .933 & 3{,}356 & .533 \\
Contrast write $r_L$ & .558 & 1.000 & 4{,}627 & .792 & .617 & .978 & 4{,}672 & .772 \\
Random J-lens vectors & .208 & .667 & 1{,}451 & .225 & .128 & .711 & 828 & .028 \\
Random direction & .167 & .450 & 1{,}166 & .117 & .178 & .911 & 1{,}491 & .083 \\
Thinking & .900 & .967 & 9{,}891 & .983 & .883 & 1.000 & 9{,}618 & .967 \\
\bottomrule
\end{tabular}
\end{table*}

\Cref{tab:main} shows the confirmations: rescue accuracy rises from 0.067 to 0.742 on Qwen3-14B and from 0.094 to 0.700 on
Qwen3-8B, beating both random controls; pooled over eleven Qwen3-8B MATH runs, the write lowers guard accuracy by 5.9 points [2.5, 9.5] (\cref{app:confirm}).
Under the loop rule, Qwen3-8B beats its non-J-space component by $+0.317$ and
is not distinguishable from the contrast write at layer 25 ($+0.083$, $p = 0.11$; \cref{app:confirm}); at the same layer and steps
it beats the contrast at equal norm (\cref{tab:prompts8b}) but not at the contrast's own best dose, to which it is equivalent within 0.10 in the pre-specified run below (\cref{app:dose,app:prespec}), as the Qwen3-14B write is to its same-layer contrast and non-J-space component (\cref{app:confirm}). The confirmations use different layers (and, on 8B, windows) for the two writes, and 8B's selection rule had a relaxed loop cap (\cref{app:confirm}).
Qwen3-4B also improves on 81 held-out items with Qwen3-8B's rescue/guard labels (0.796 vs.\ 0.599 non-thinking, 0.574 for random
J-lens vectors, and 0.747 non-J-space; \cref{app:4b}). One of the authors, on separate hardware, found the Qwen3-8B contrast write at
layer 25 gains $+17.9$ points [$+10.5$, $+25.9$] on 81 held-out items (\cref{app:replication}).

\paragraph{Pre-specified confirmation.} A further Qwen3-8B run fixed its items, arms, and five tests before screening; all five hold (\cref{app:prespec}). On 150 new MATH non-thinking failures and 200 recent competition problems the write solves 0.398 and 0.428 (non-thinking 0.084 and 0.137), and thinking 0.504 and 0.585 at about 1.5 times its median tokens.

\paragraph{Comparison with forcing ``Okay''.} In Qwen3, a leading ``Okay'' induces reasoning \citep{midthink}. With thinking capped at the write's median length over rescue and guard items, forced ``Okay'' solves 0.492 of the Qwen3-8B rescue
items against the write's 0.667 ($+0.175$ [0.067, 0.292], $p = 0.006$), though on rescue items the write uses more tokens; on Qwen3-14B development items, with similar generated
tokens, forced ``Okay'' and the layer-28 write are not distinguishable ($+0.023$, $p = 0.83$; \cref{app:okay}). Appending ``Let's think step by step'' \citep{kojima} or a
check-your-work instruction to the problem does not rescue (\cref{tab:replay}).

\subsection{Readable J-lens vectors}
\label{sec:tokens-carry}
The 25 vectors of Qwen3-8B's layer-15 $\dJ$ were labeled before the readable-vector experiments by a blind language-model rater
shown the tokens, the criterion (readable reasoning or self-talk words), and calibration examples, but no coefficients or outcomes
(\cref{app:fresh}). Four are readable (``trying'', ``pensar'', ``\ja{んです}'', ``\ja{じゃない}''):
22\% of the coefficient mass but 78\% of the norm of $\dJ$ (the other 21: 77\%; mean pairwise cosine 0.24 vs.\ $-0.01$). Each part is written at its size inside $\dJ$, so the parts sum to $\dJ$ (\cref{tab:tokens}).

\begin{table}[t]
\centering
\footnotesize
\setlength{\tabcolsep}{2pt}
\caption{Qwen3-8B, readable vs.\ other vectors (layer 15, 9 steps), each written at its size inside $\dJ$; fresh: 90 fresh
problems; fits: pursuits over random unit vectors or unembedding rows fitted to the same contrast, at 25 vectors and at the vector count
that matches $\dJ$'s coverage of it (cosine 0.41). Readable minus other: $+0.517$ [0.417, 0.617] on
the confirmation items and $+0.244$ [0.152, 0.333] (Holm $p < 10^{-4}$) on fresh problems, where readable vs.\ full lies within
$\pm 0.10$. Full-norm parts and random J-lens vector controls: \cref{tab:readable8b}. --: not run.}
\label{tab:tokens}
\begin{tabular}{lrrr}
\toprule
& \multicolumn{2}{c}{Confirm.\ (2 seeds)} & Fresh (3 seeds) \\
\cmidrule(lr){2-3}\cmidrule(lr){4-4}
Direction & Rescue & Guard & Rescue \\
\midrule
Non-thinking & .125 & 1.000 & .141 \\
Full $\dJ$ (25 vectors) & .700 & .883 & .407 \\
Readable part (4 vectors) & \textbf{.708} & .983 & \textbf{.426} \\
Other part (21 vectors) & .192 & .983 & .181 \\
Random fit (25/57 vectors) & -- & -- & .407/.274 \\
Unembedding fit (25/51) & -- & -- & .352/.300 \\
\bottomrule
\end{tabular}
\end{table}

Written jointly, the four-vector readable part matches the full write (0.708 vs.\ 0.700), so the causal unit in this test
is the four-vector subset; the other 21 vectors, with about the same coverage of the contrast (cosine 0.263 vs.\ 0.266), gain far less
(0.192; \cref{tab:tokens}). Which four vectors are written matters: four other fitted vectors with the readable coefficients solve 0.144,
and the four non-readable J-lens vectors that best fit $\dJ$ solve 0.344 (\cref{app:dose}). A replication with three fresh seeds on these items (0.700 vs.\ 0.683 for the full $\dJ$) and the pre-specified run on new problems (0.378 vs.\ 0.398) are each non-inferior at a 0.10 margin, and two fresh sets
repeat the split (readable minus full $+0.02$ and $-0.05$, the second not shown non-inferior; \cref{app:fresh,app:prespec}). On Qwen3-14B development items, a non-blind eight-vector readable split retains about
three-quarters of the full direction's gain but falls short of it (\cref{app:fresh}).
Two controls test the interpretation. First, the lens is the most compact of three dictionaries: fits over random unit vectors and over
unembedding rows need 57 and 51 vectors to cover the contrast as well as $\dJ$'s 25, and at that coverage they solve less (\cref{tab:tokens}); at 25 vectors the random-vector fit matches $\dJ$. On a second fresh set
and on Qwen3-4B, the lens again leads at matched coverage (\cref{app:fresh}). Second, in a fresh-seed run on the first fresh set, the write scores 0.411 against 0.241 for ``Okay,'' and 0.156 for
``Maybe, yeah'' as answer text (Holm $p < 10^{-4}$; \cref{app:fresh}).

\subsection{Contrast prompts and cross-model transfer}
\label{sec:needs}
\paragraph{Prompts.} The write does not need task content. Fitted from 100 everyday non-mathematical questions, the J-space component
solves 0.708 of Qwen3-8B's rescue items against 0.721 for the math-fitted one ($-0.013$ [$-0.079$, $+0.054$]). Five
everyday questions suffice: their J-space component solves 0.696 against 0.108 unsteered ($+0.588$ [0.496, 0.679]) with guard accuracy unchanged (\cref{app:prompts}).

\paragraph{Other model sizes.} In a transfer matrix, a direction's token ids and weights were rebuilt in another Qwen3
size's lens and written with that size's dose. Rebuilt in Qwen3-8B's lens, they steer Qwen3-8B from either source: from Qwen3-14B
$+0.550$ over unsteered, as good as 8B's own J-space component ($+0.042$ [$-0.050$, $+0.133$]), and from Qwen3-4B $+0.408$. Rebuilt into Qwen3-4B or Qwen3-14B, transfers give $-0.025$ to $+0.042$ (\cref{app:transfer}).

\paragraph{Timing.} In the pre-specified run the write leads a replay of each steered output's first nine tokens without the write by $+0.140$ [0.091, 0.189] and a fixed nine-token opener by $+0.131$ [0.082, 0.180] (\cref{app:prespec}); on Qwen3-14B (its own replay and opener), by $+0.144$ and $+0.278$ (\cref{app:replay}). On Qwen3-8B's confirmation items this replay recovers about two-thirds of the re-created write's gain (\cref{app:replay}); the rest depends on the written states. A per-token lens controller did no better than
unsteered generation (\cref{app:window}).

\subsection{gpt-oss-20b}
\label{sec:gptoss}
gpt-oss-20b has effort settings rather than a thinking switch; we take low effort as the non-thinking mode and high effort as the
thinking mode. Rescue items are competition problems (\cref{tab:sources,app:gptoss}), and the contrast is
fitted at layer 17 on 48 items disjoint from both confirmation sets. In this second model family, a contrast write moves low
effort toward medium effort; it is gentler and much longer than the Qwen3 writes ($f = 0.2$ over the first 2{,}048 decoding
steps); dose and window were chosen on development items (\cref{app:gptoss-select}) and then confirmed twice, on disjoint item sets
and different hardware (\cref{tab:gptoss-confirm}).

\begin{table}[t]
\centering
\footnotesize
\setlength{\tabcolsep}{3pt}
\caption{gpt-oss-20b, two confirmations on untouched items. Contrast write: $f = 0.2$ over 2{,}048 steps; random
direction: same norm; effort settings unsteered. Items: 90 rescue + 30 guard each, the two sets disjoint; 2 seeds
with the released 4-bit (MXFP4) weights and 4 seeds in bf16. Write vs.\ low effort: $+0.422$ [0.34, 0.51] and $+0.389$ [0.317, 0.464]; vs.\ the random
direction: $+0.422$ and $+0.433$ [0.358, 0.508]; 2{,}048 vs.\ 128 steps: $+0.269$ [0.203, 0.336] (all Holm $p \le 4 \times 10^{-4}$).
The write nears medium effort at a similar length (median 10.6k vs.\ 11.1k tokens; difference $-0.047$ [$-0.108$, $+0.014$]). In
confirmation 1, all 20 hand-checked solutions derive their answer in the trace. --: not run.}
\label{tab:gptoss-confirm}
\begin{tabular}{lrrrr}
\toprule
& \multicolumn{2}{c}{Conf.\ 1 (MXFP4)} & \multicolumn{2}{c}{Conf.\ 2 (bf16)} \\
\cmidrule(lr){2-3}\cmidrule(lr){4-5}
& Rescue & Guard & Rescue & Guard \\
\midrule
Low effort & .033 & .85 & .103 & .97 \\
Contrast write & \textbf{.456} & .95 & \textbf{.492} & .99 \\
Random direction & .033 & .22 & .058 & .39 \\
Write, 128 steps & -- & -- & .222 & .99 \\
Medium effort & -- & -- & .539 & -- \\
\bottomrule
\end{tabular}
\end{table}

\paragraph{Signed fits.} On gpt-oss, 300-vector signed fits of the 891-prompt contrast rescue, whereas the 25-vector J-space component, at cosine 0.21 with the 48-item contrast, does not (0.000 on confirmation 1's rescue items). On confirmation 2's 90 rescue items, new to the signed fits, the
main fit adds $+0.181$ [0.119, 0.241] over low effort and the transposed-lens fit $+0.289$ [0.215, 0.367] (both Holm
$p = 2 \times 10^{-4}$), each at least $+0.24$ above the random-target lens fit (\cref{app:gptoss-lens,app:gptoss-lens-confirm}).

\paragraph{Effort settings.}
\label{sec:effort}
Added on top of the medium setting, the write lifts 140 AIME problems from 57.9\% to 72.9\%, near the high setting's 77.1\%, and its median length from 10{,}079 to 38{,}683 tokens (high: 43{,}043; \cref{app:effort}).

\subsection{Steering across model families}
\label{sec:breadth}
\label{sec:broad}
We ran the contrast write, with no lens fit, on the five breadth models (\cref{sec:setup}), none used to develop it,
from four families, each with its own mode template; R1-Distill has no native switch, so its non-thinking condition prefills an empty think block.
The contrast comes from five
everyday questions; one write per model is picked on a third of its rescue items and confirmed on the other two-thirds with three
fresh seeds, under a rule requiring at least 10 points over non-thinking generation (Holm-adjusted $p < 0.05$ across the five
models) and a win over a random direction of the same norm, layer, and window. All five
meet it (Holm-adjusted $p < 10^{-4}$): the write adds 32--42 points, beats the random direction by 25--53 points, and closes 46--71\% of
the gap to thinking (\cref{tab:broad}). A random direction alone helps Qwen3-0.6B and Nemotron-Nano-8B,
and many of Qwen3-1.7B's non-thinking failures are format errors whose correction leaves its gain nearly unchanged (\cref{app:breadth}).
On Gemma-4-12B-it, a separate study wrote the five-question contrast at layer 19 ($f=1.6$, 9 steps), chosen on
19 other items. On 68 held-out rescue items with three fresh seeds,
it reaches 32.8\% against 21.6\% unsteered ($+11.3$ points [$+2.5$, $+19.6$], $p = 0.017$) and 21.1\% for the random direction. This
meets the preset rule (at least 10 points, $p < 0.05$, above the random direction; \cref{app:gemma}).

\begin{figure}[t]
\centering
\includegraphics[width=0.78\columnwidth]{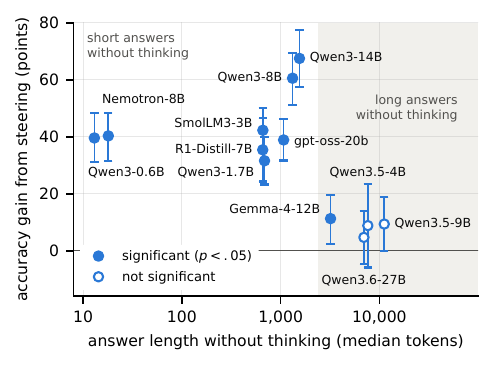}
\caption{Accuracy gain of each model's write over non-thinking generation on its own rescue items, in points with 95\% intervals,
against the median length of the non-thinking answers on those items. Shaded: models whose non-thinking answers are already long.
Filled: significant ($p<.05$); open: not significant. Writes and item sets differ by model. The five breadth models use contrast writes selected on development items and one-sample screens;
Gemma-4-12B-it uses a five-question contrast ($f=1.6$, 9 steps), a four-sample screen, and three seeds.
Qwen3.5-9B uses a contrast write ($f=0.1$, 2{,}048 steps) and a four-sample screen;
Qwen3.5-4B uses a 25-vector J-space component and a two-sample AIME screen.
Qwen3.6-27B shows the best of seven exploratory contrast writes ($f=0.4$, 9 steps).
The three newer Qwen models each report two seeds.
Qwen3-4B is omitted (its confirmation reports all held-out items, not a rescue set).}
\label{fig:where}
\end{figure}

\label{sec:boundary}
On Qwen3.5-4B, Qwen3.5-9B \citep{qwen35}, and Qwen3.6-27B \citep{qwen36} the gain is smaller and not significant; each model is
reported on two seeds (experiment details in \cref{app:qwen35}). On the 9B the contrast write adds $+9.4$ points [$0.0$, $+18.8$]
on its own 32 rescue items (failed on all four non-thinking samples, solved with thinking). On the 4B the J-space component adds $+8.8$ points [$-5.9$, $+23.5$] on 34 AIME rescue items. On the 27B the best of seven contrast writes in an exploratory layer sweep adds $+4.7$ points [$-4.7$, $+14.1$] on 32 rescue
items (\cref{app:qwen35}). Two things set these models apart (\cref{fig:where}). First, they already reason
without thinking: their non-thinking answers are worked solutions (13\% of the 9B's contain a thinking trace), and thinking adds
little to them: on a shared set of 40 AIME problems it adds 7.5 points on the 9B and on the 27B, against 39 on gpt-oss-20b, and the
4B's non-thinking mode answers 74\% of 875 AIME problems. Second, these answers are already long: on rescue items their median runs
from about 7{,}000 to 11{,}200 tokens, against 13 to about 1{,}500 tokens on the models where the write helps most, which often state an
answer without working; Gemma-4-12B-it, with an 11-point gain, lies between at about 3{,}200 tokens. On the 9B and 27B the written direction leans the same way as Qwen3's, more weakly: through the lens it
reads as ``somebody'', ``somehow'', ``maybe'', with 5 words of a list of 63 thinking words, fixed before these readouts were read, in its top 100 against 9--16 on Qwen3
(the 4B's reads as topic words such as ``context''; \cref{app:readouts}). One possible explanation is that an intervention intended to
elicit reasoning has little left to add when non-thinking answers already contain long worked solutions.

\subsection{Unselected evaluations and token cost}
\label{sec:tokens}
\label{sec:unselected}
\label{sec:olympiad}
On the 362 OlympiadBench problems, the Qwen3-14B
write raises accuracy from 60.9\% to 80.8\% in a pre-specified run with three seeds ($+19.9$ points [$+16.1$, $+23.7$]).
Thinking solves 84.3\% and the contrast write 81.5\% (\cref{app:olympiad}). In a pre-specified three-seed rerun, the Qwen3-8B write
leads unsteered by $+11.6$ [$+7.7$, $+15.6$] (two seeds: $+14.2$) but not the fixed opener ($+2.2$) or the contrast write ($-1.4$); the lenient reader, applied after the run, gives $+16.9$ and $+6.5$ (\cref{app:olympiad}).

Applied unchanged to 1{,}500 problems from MATH, MMLU-Pro, BBH, ARC, and GSM8K that were not selected using Qwen3-8B's performance,
the write gives 0.876 vs.\ 0.846 unsteered ($+0.030$ [0.012,
0.049]), with gains on MATH and MMLU-Pro and none on BBH, ARC, or GSM8K (an earlier Qwen3-8B study on these items set the
development plan, and this run reuses its first seed; \cref{tab:itemsets}). The Qwen3-14B write gives $+0.039$ [0.017, 0.060] on 750 problems sampled by the same procedure.

\begin{figure}[t]
\centering
\includegraphics[width=0.78\columnwidth]{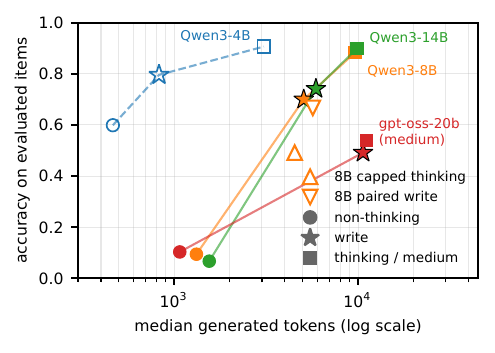}
\caption{Accuracy against median generated tokens on each model's confirmation items (\cref{tab:main,tab:gptoss-confirm}; Qwen3-4B, open markers: 81 held-out MATH items; gpt-oss-20b: medium effort as thinking). Triangles: the two-seed Qwen3-8B capped-thinking comparison and its paired write (\cref{app:okay}).}
\label{fig:tokens}
\end{figure}

\Cref{fig:tokens} gives accuracy and median generated tokens separately for Qwen3-14B, 8B, 4B (all 81 items), and gpt-oss-20b (other models: \cref{fig:tokens-more}).

\section{Discussion and conclusion}
\label{sec:discussion}

\paragraph{Reasoning-mode control.} A write at one layer can change whether a model produces an extended reasoning-style trace before
answering. On Qwen3, the 9--33-step intervention ends well before the resulting trace, and the behavioral change accompanies higher
accuracy. The experiments therefore show that reasoning behavior can be controlled through the internal state as well as through an
output budget or mode setting.

\paragraph{Causal interpretation.} The causal evidence holds for the jointly written subset. On Qwen3-8B, writing the four
readable J-lens vectors together reproduces the full 25-vector intervention, while the other 21 contribute substantially less, and
replacing the four with other J-lens vectors at the same coefficients and norm loses most of the gain. The subset is thus a component
that causally affects the observed reasoning behavior, and which vectors it contains matters. Its token labels, four
reasoning or self-talk words, suggest what the component expresses.

Writing the contrast or its J-space component gives large gains on selected non-thinking failures. The Qwen3-8B decomposition localizes much of the reported effect to a jointly written four-vector readable
subset, providing a causal and interpretable intervention.

\section{Limitations and future work}
\label{sec:limitations}

\paragraph{Limitations.} Most experiments select non-thinking failures and test math tasks;
on unselected mixed benchmarks the gains are 3--4 points and uneven, while on OlympiadBench Qwen3-14B and 8B gain 19.9 and 11.6 points. Some evaluations use one seed, and the OlympiadBench release lacks problem years. In the pre-specified Qwen3-8B confirmation, the write uses two-thirds of thinking's tokens and trails thinking by 11--16 points, and a fixed nine-token opener recovers 58--70\% of the write's gain. Budgeted thinking matches the layer-28 write on Qwen3-14B development items and the write on unselected Qwen3-8B problems, but not on
Qwen3-8B rescue items, and ties it when both are cut at 4{,}096 tokens. The full contrast, at its own dose, steers as well as the J-space component on Qwen3-8B, so the lens adds a reading of the intervention. At Qwen3-14B's layer 17, where the effect is strongest yet the J-space component holds only 15.7\% of the contrast's squared norm, the result shows direction-specific steering more than a lens reading. The results do not establish a unique or complete representation of reasoning.

\paragraph{Future work.} Open questions remain about individual vectors (whether any one is sufficient or necessary), about
alternative decompositions of the same contrast, and about how a brief write sustains a much longer trace. Tests would vary the write's length and compare the write with its opening words on more unselected benchmarks.

\section*{Impact Statement}
This work studies whether a brief internal intervention can induce sustained reasoning behavior in a model configured for
non-thinking generation. The intervention changes both task accuracy and generated length, and its token-associated components
provide targets for causal tests of reasoning-mode control. Similar interventions could affect other behaviors of open-weight
models.

\bibliography{references}
\bibliographystyle{icml2026}

\newpage
\appendix
\onecolumn
\section{The Jacobian lens: a primer}
\label{app:primer}
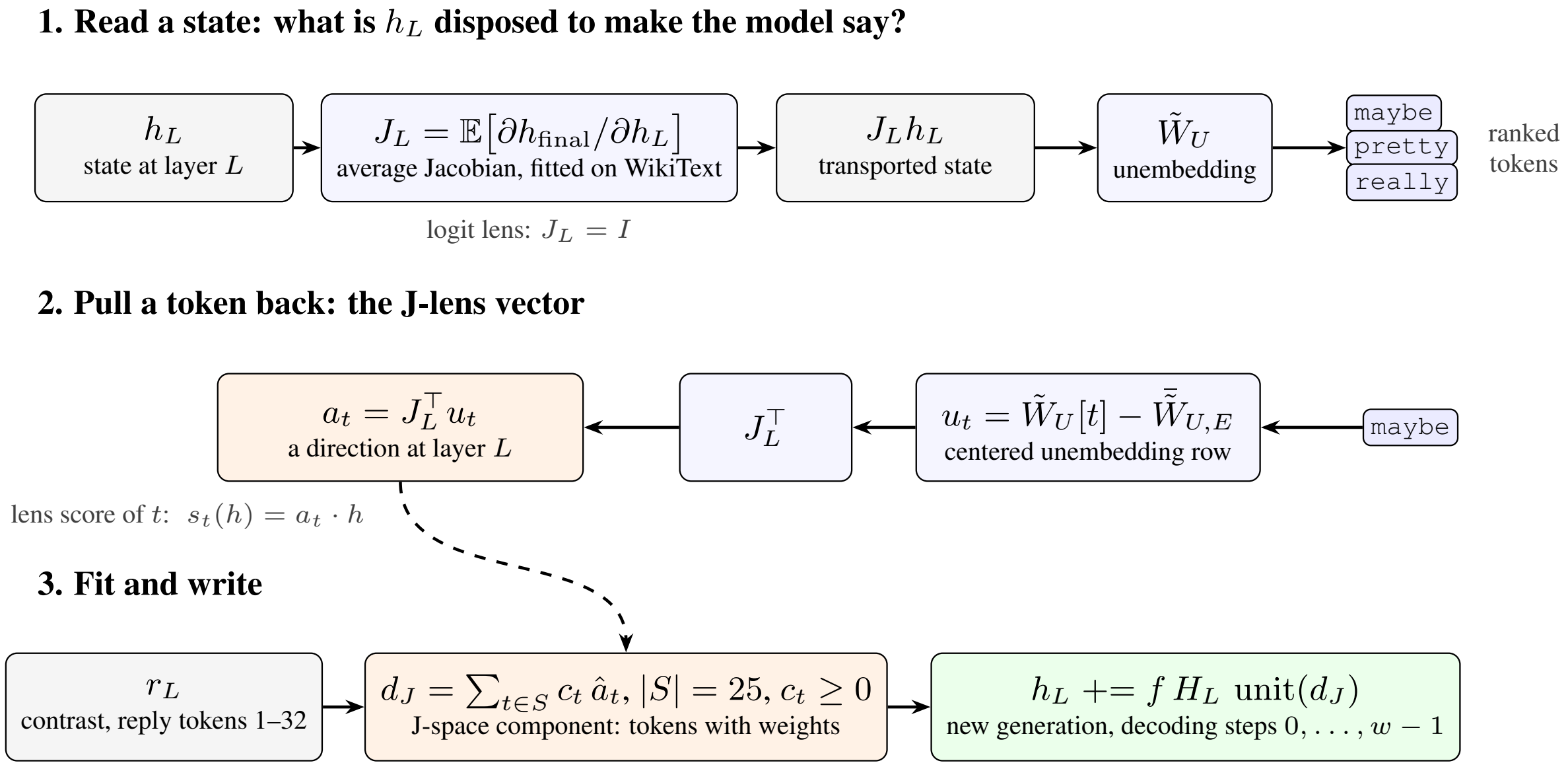
\begin{figure}[h]
\centering
\resizebox{0.92\textwidth}{!}{%
\begin{tikzpicture}[
  font=\small,
  box/.style={draw, rounded corners=3pt, align=center, inner sep=4pt, fill=#1},
  box/.default=white,
  head/.style={font=\small\bfseries, anchor=west},
  arr/.style={-{Stealth[length=5pt]}, thick},
  tok/.style={draw, rounded corners=2pt, inner sep=2pt, font=\scriptsize\ttfamily, fill=blue!8},
  note/.style={font=\scriptsize, align=center, text=black!75},
]
\node[head] at (-1.3,1.15) {1. Read a state: what is $h_L$ disposed to make the model say?};
\node[box=gray!8, minimum width=2.4cm, minimum height=1.0cm] (h) at (0,0) {$h_L$\\[-1pt]\scriptsize state at layer $L$};
\node[box=blue!4, minimum width=3.0cm, minimum height=1.0cm] (J) at (3.4,0) {$J_L=\mathbb{E}\bigl[\partial h_{\mathrm{final}}/\partial h_L\bigr]$\\[-1pt]\scriptsize average Jacobian, fitted on WikiText};
\node[box=gray!8, minimum width=2.4cm, minimum height=1.0cm] (hf) at (6.9,0) {$J_L h_L$\\[-1pt]\scriptsize transported state};
\node[box=blue!4, minimum width=1.6cm, minimum height=1.0cm] (U) at (9.5,0) {$\tilde W_U$\\[-1pt]\scriptsize unembedding};
\node[tok, anchor=west] (r1) at (11.0,0.32) {maybe};
\node[tok, anchor=west] (r2) at (11.0,0.0) {pretty};
\node[tok, anchor=west] (r3) at (11.0,-0.32) {really};
\node[note, anchor=west] at (12.2,0) {ranked\\tokens};
\draw[arr] (h) -- (J); \draw[arr] (J) -- (hf); \draw[arr] (hf) -- (U); \draw[arr] (U.east) -- (r2.west);
\node[note] at (3.4,-0.78) {logit lens: $J_L = I$};

\node[head] at (-1.3,-1.45) {2. Pull a token back: the J-lens vector};
\node[tok] (t) at (11.6,-2.6) {maybe};
\node[box=blue!4, minimum width=3.2cm, minimum height=1.0cm] (u) at (8.6,-2.6) {$u_t=\tilde W_U[t]-\bar{\tilde W}_{U,E}$\\[-1pt]\scriptsize centered unembedding row};
\node[box=blue!4, minimum width=1.6cm, minimum height=1.0cm] (JT) at (5.6,-2.6) {$J_L^{\top}$};
\node[box=orange!10, minimum width=3.4cm, minimum height=1.0cm] (a) at (2.2,-2.6) {$a_t=J_L^{\top}u_t$\\[-1pt]\scriptsize a direction at layer $L$};
\draw[arr] (t) -- (u); \draw[arr] (u) -- (JT); \draw[arr] (JT) -- (a);
\node[note, anchor=north east] at ([xshift=-6pt, yshift=-2pt]a.south) {lens score of $t$: $\;s_t(h)=a_t\cdot h$};

\node[head] at (-1.3,-4.05) {3. Fit and write};
\node[box=gray!8, minimum width=2.4cm, minimum height=1.0cm] (r) at (0,-5.2) {$r_L$\\[-1pt]\scriptsize contrast, reply tokens 1--32};
\node[box=orange!10, minimum width=4.2cm, minimum height=1.0cm] (dJ) at (4.3,-5.2) {$\dJ=\sum_{t\in S}c_t\,\hat a_t$,\ $|S|=25$,\ $c_t\ge0$\\[-1pt]\scriptsize J-space component: tokens with weights};
\node[box=green!8, minimum width=4.2cm, minimum height=1.0cm] (w) at (9.6,-5.2) {$h_L \mathrel{+}= f\,H_L\,\unit(\dJ)$\\[-1pt]\scriptsize new generation, decoding steps $0,\dots,w-1$};
\draw[arr] (r) -- (dJ); \draw[arr] (dJ) -- (w);
\draw[arr, dashed] (a.south) to[out=-90, in=90] (dJ.north);
\end{tikzpicture}}
\caption{The Jacobian lens and its three uses in this paper. (1) The lens reads a layer-$L$ state by transporting it to the final layer
with the average Jacobian and unembedding it; the logit lens is the special case $J_L = I$ (example tokens: the top three of the
readout of the Qwen3-14B layer-17 thinking-mode contrast). (2) Pulling a token's centered unembedding row
back through $J_L^{\top}$ gives its J-lens vector, the layer-$L$ direction that raises the token's lens score fastest. (3) The contrast
between thinking and non-thinking replies is fitted by 25 J-lens vectors, and the fit is written into a new non-thinking generation.}
\label{fig:primer}
\end{figure}

This section explains the Jacobian lens of \citet{gurnee2026} and how the paper uses it (\cref{fig:primer}).

\paragraph{Reading a state.} A \emph{lens} asks what an earlier state $h_L$ would make the model say. The Jacobian lens transports $h_L$ to the final layer with the average Jacobian of the
final state with respect to the layer-$L$ state, then applies the final normalization and the unembedding:
\[
\mathrm{lens}_L(h) = \mathrm{softmax}\bigl(W_U\, \mathrm{norm}(J_L h)\bigr), \qquad J_L = \mathbb{E}\Bigl[\frac{\partial h_{\mathrm{final}}}{\partial h_L}\Bigr].
\]
The average runs over the prompts of a text corpus, over source positions, and, for each source position, over that position and
every later target position. Because $J_L$ is an average, it approximates the model's response; \cref{app:layer} compares the two at the steering layers.

\paragraph{J-lens vectors.} The lens score of a token $t$ is linear in the state: $s_t(h) = u_t \cdot J_L h
= a_t \cdot h$, where $u_t$ is the token's effective unembedding row centered on the mean over the eligible vocabulary
(\cref{sec:method}). The J-lens vector $a_t = J_L^{\top} u_t$ is therefore the layer-$L$ direction along which the lens score of $t$
rises fastest. \citet{gurnee2026} define the J-lens vectors as the rows of $W_U J_L$; we fold in the normalization gain and center the rows.

\paragraph{What a token label establishes.} The lens construction ties each J-lens vector to one token: adding the vector
raises that token's lens score (above). The token is therefore a label for the vector. It lets the written direction be inspected and
edited label by label, but what the vectors do in generation is established by interventions. On Qwen3-8B, the four vectors whose
tokens a blind language model marked as reasoning or self-talk words, written jointly at their size inside $\dJ$ (each with its coefficient in the full write), rescue as many items as all 25, and four other fitted vectors written with the same coefficients and norm rescue far fewer (\cref{sec:tokens-carry}). The same-coefficient comparison tests whether the effect depends on which vectors are written, and its causal result applies to the four written jointly.

\section{Experiment details and further results}
\label{app:results}
This appendix gives the protocol details, full tables, and controls behind the main-text results, in the order of
\cref{sec:experiments}.

\subsection{Item sets and sources}
\label{app:itemsets}
\label{app:sources}
\Cref{tab:itemsets} lists every item set and its uses; \cref{tab:sources} gives the sources of items, models, and lenses.
\begin{table}[!htbp]
\centering
\scriptsize \setlength{\tabcolsep}{2pt} \caption{Item sets behind the reported results; items are rescue + guard where both exist. Fit: built a direction or $H_L$. Select:
steered outcomes on it chose a setting. Fixed: evaluates a write fixed before the run, on held-out items (\cref{sec:setup}). Seeds:
the first run's, then later runs on the same items, with fresh seeds unless marked. Gemma-4-12B-it's earlier runs, on 8 and 27 items, are described in \cref{app:gemma}. On gpt-oss, guard items are solved on all four
attempts. $^{a}$The prompt-count study on
these items chose the five-question contrast of the five further models and Gemma-4-12B-it, and the run of \cref{app:dose} chose the dose of the layer-15 contrast write ($f = 0.8$) compared in the pre-specified runs; no setting of the $\dJ$ write was chosen on them. $^{b}$Before the
Qwen3-8B study, a two-seed study on these items ran an earlier Qwen3-8B J-space direction (no gain), contrast writes, and thinking
budgets; its contrast-write result set the Qwen3-8B development plan (a dose ladder at two preset layers, not a layer scan first). The
reported run reuses its first seed; its contrast writes and budget are the two-seed run of \cref{app:unselected}. $^{c}$Seeds already used by earlier Qwen3-4B contrast writes on these items. $^{d}$Earlier lens fits on these items led to the
signed-fit design, tested on confirmation 2.}
\label{tab:itemsets}
\begin{tabular}{@{}>{\raggedright\arraybackslash}p{5.2cm}>{\raggedright\arraybackslash}p{1.5cm}ccc>{\raggedright\arraybackslash}p{4.0cm}>{\raggedright\arraybackslash}p{3.4cm}@{}}
\toprule
Item set & Items & Fit & Select & Fixed & Seeds; later runs & Used in \\
\midrule
\multicolumn{7}{@{}l}{\textit{Qwen3-14B}} \\
First development: GSM8K and BBH & 19 & \checkmark & \checkmark & -- & 3 & \cref{sec:confirm} \\
Second development: GSM8K-train and BBH, disjoint from the first & 43 & -- & \checkmark & -- & 2; the readable split and the ``Okay'' comparison reuse them & \cref{app:confirm,app:layer,app:window,app:okay,app:fresh} \\
Confirmation: untouched, mostly MATH level 4--5 & 60 + 30 & -- & -- & \checkmark & 2; transfer matrix 2; same-layer comparison, replay, and opener 3 & \cref{tab:main,app:confirm,app:transfer,app:replay} \\
Unselected benchmarks (150 each), none used by a Qwen3-14B fit or selection & 750 & -- & -- & \checkmark & 1 & \cref{app:unselected} \\
OlympiadBench, integer answers & 362 & -- & -- & \checkmark & 1; pre-specified rerun 3 & \cref{app:olympiad} \\
\multicolumn{7}{@{}l}{\textit{Qwen3-8B}} \\
Fit prompts (also Qwen3-4B, gpt-oss fits) & 891 & \checkmark & -- & -- & -- & \cref{tab:settings,app:details} \\
Development: MATH level 4--5 & 60 + 30 & -- & \checkmark & -- & 2 & \cref{app:layer,app:window} \\
Confirmation: untouched MATH level 4--5 & 60 + 30 & -- & ($\checkmark$)$^{a}$ & \checkmark & 3; prompt type 4, count 2; readable split 2, rerun 3, reused by the prefix replay, the contrast dose run, and the non-readable four-vector run; text openers 3; prompts 3; ``Okay'' 2, reused by the fixed-direction transfers; transfer matrix 2 & \cref{tab:main,tab:tokens,tab:readable8b,tab:prompts8b,app:okay,tab:replay,app:dose,app:transfer} \\
First set of fresh problems & 90 + 30 & -- & -- & \checkmark & 3; text cues 3; contrast dose 3, reused & \cref{tab:tokens,app:fresh,app:dose} \\
Second set of fresh problems & 90 + 30 & -- & -- & \checkmark & 3; build sweep 2 & \cref{app:fresh,app:layer} \\
Pre-specified confirmation: new MATH problems & 150 + 100 & -- & -- & \checkmark & 3; capped-write run 3, reused & \cref{app:prespec} \\
Pre-specified confirmation: recent competition problems & 200 & -- & -- & \checkmark & 3 & \cref{app:prespec} \\
Per-token controller: held-out part of a hash split & 25 + 24 & -- & -- & \checkmark & 2 & \cref{app:window} \\
Unselected benchmarks (300 each) & 1{,}500 & -- & ($\checkmark$)$^{b}$ & \checkmark & 1, reused$^{b}$ & \cref{app:unselected} \\
OlympiadBench, integer answers & 362 & -- & -- & \checkmark & 2; pre-specified rerun 3 & \cref{app:olympiad} \\
\multicolumn{7}{@{}l}{\textit{Qwen3-4B}} \\
Held-out MATH items with Qwen3-8B's labels & 81 & -- & -- & \checkmark & 2, reused$^{c}$; transfer matrix 2 & \cref{app:4b,app:transfer,app:replication} \\
Fresh problems & 90 + 30 & -- & -- & \checkmark & 3 & \cref{app:fresh} \\
\multicolumn{7}{@{}l}{\textit{Qwen3-4B, 8B, and 14B}} \\
AIME 1983--2026, another model's labels & 140 & -- & -- & \checkmark & 2, 2, 1; Qwen3-8B second run 2 & \cref{app:unselected} \\
\multicolumn{7}{@{}l}{\textit{gpt-oss-20b}} \\
Contrast problems & 48 & \checkmark & -- & -- & -- & \cref{tab:settings} \\
Development: window and build; dose and layer & 171 + 30; 26 + 16 & -- & \checkmark & -- & 4; 2 & \cref{app:gptoss-select} \\
Confirmation 1: untouched competition problems & 90 + 30 & -- & ($\checkmark$)$^{d}$ & \checkmark & 2; lens study 1 per GPU & \cref{tab:gptoss-confirm,app:gptoss-lens} \\
Confirmation 2: untouched competition problems & 90 + 30 & -- & -- & \checkmark & 4; signed fits 3 & \cref{tab:gptoss-confirm,app:gptoss-lens-confirm} \\
AIME (effort settings) & 140 & -- & -- & \checkmark & 1 & \cref{app:effort} \\
\multicolumn{7}{@{}l}{\textit{Other models}} \\
Five further models and Gemma-4-12B-it: five everyday questions & 5 & \checkmark & -- & -- & -- & \cref{app:breadth,app:gemma} \\
Five further models: development third & 23--42 & -- & \checkmark & -- & 1 & \cref{app:breadth} \\
Five further models: the other two thirds & 48--86 + 1--30 & -- & -- & \checkmark & 3 & \cref{tab:broad} \\
Gemma-4-12B-it: development items & 19 & -- & \checkmark & -- & 1 per round & \cref{app:gemma} \\
Gemma-4-12B-it: untouched rescue items (four non-thinking samples) & 68 & -- & -- & \checkmark & 3; thinking 2 & \cref{app:gemma} \\
Qwen3.5-9B: rescue items (four non-thinking samples) & 32 + 30 & -- & -- & \checkmark & 2 & \cref{app:qwen35} \\
Qwen3.5-4B: AIME rescue items (two non-thinking samples); settings from 17 others & 34 + 30 & -- & -- & \checkmark & 2 & \cref{app:qwen35} \\
Qwen3.6-27B: rescue items (four non-thinking samples) & 32 + 16 & -- & \checkmark & -- & 2 & \cref{app:qwen35} \\
\bottomrule
\end{tabular}
\end{table}

\begin{table}[h]
\centering
\footnotesize
\caption{Sources of items, models, and lenses.}
\label{tab:sources}
\begin{tabular}{p{6.2cm}p{9.4cm}}
\toprule
Use & Hugging Face repository \\
\midrule
MATH \citep{math} (train levels 4--5; test) & \texttt{EleutherAI/hendrycks\_math} \\
MATH-500 \citep{lightman2023} & \texttt{HuggingFaceH4/MATH-500} \\
GSM8K \citep{gsm8k} & \texttt{openai/gsm8k} (main) \\
BBH \citep{bbh} & \texttt{lukaemon/bbh} \\
MMLU-Pro \citep{mmlupro} & \texttt{TIGER-Lab/MMLU-Pro} \\
ARC-Challenge \citep{arc} & \texttt{allenai/ai2\_arc} \\
OlympiadBench \citep{olympiadbench} (\texttt{OE\_TO\_maths\_en\_COMP}, integer answers) & \texttt{Hothan/OlympiadBench} \\
AIME 1983--2023 \citep{aimekaggle} & \texttt{gneubig/aime-1983-2024} \\
AIME 1983--2024 (Qwen3.5-4B) \citep{aimezhang} & \texttt{di-zhang-fdu/AIME\_1983\_2024} \\
AIME 2024 \citep{aime2024h4} & \texttt{HuggingFaceH4/aime\_2024} \\
AIME 2025, 2026; HMMT, CMIMC, SMT, BRUMO \citep{matharena} & \texttt{MathArena/*} \\
Omni-MATH \citep{omnimath} & \texttt{KbsdJames/Omni-MATH} \\
BeyondAIME \citep{beyondaime} & \texttt{ByteDance-Seed/BeyondAIME} \\
IMO-AnswerBench \citep{imoanswerbench} (integer answers) & \texttt{OpenEvals/IMO-AnswerBench} \\
Everyday questions (Qwen3-8B contrasts) \citep{dolly} & \texttt{databricks/databricks-dolly-15k} \\
\midrule
Qwen3-0.6B / 1.7B / 4B \citep{qwen3} & \texttt{Qwen/Qwen3-\{0.6B,1.7B,4B\}} \\
Qwen3-8B / 14B \citep{qwen3} & \texttt{Qwen/Qwen3-\{8B,14B\}} \\
SmolLM3-3B \citep{smollm3} & \texttt{HuggingFaceTB/SmolLM3-3B} \\
DeepSeek-R1-Distill-Qwen-7B \citep{deepseekr1} & \texttt{deepseek-ai/DeepSeek-R1-Distill-Qwen-7B} \\
Nemotron-Nano-8B \citep{llamanemotron} & \texttt{nvidia/Llama-3.1-Nemotron-Nano-8B-v1} \\
Qwen3.5-4B / 9B \citep{qwen35} & \texttt{Qwen/Qwen3.5-\{4B,9B\}} \\
Qwen3.6-27B \citep{qwen36} & \texttt{Qwen/Qwen3.6-27B} \\
gpt-oss-20b \citep{gptoss} & \texttt{openai/gpt-oss-20b} \\
Gemma-4-12B-it \citep{gemma4} & \texttt{google/gemma-4-12B-it} \\
\midrule
Jacobian lenses \citep{gurnee2026} via Neuronpedia \citep{neuronpedia} & \texttt{neuronpedia/jacobian-lens} \\
Qwen3.5-9B lens \citep{q35lens} & \texttt{bcywinski/jacobian-lens-qwen3.5-9b} \\
\bottomrule
\end{tabular}
\end{table}

\subsection{Method, generation, and scoring details}
\label{app:details}
\paragraph{Contrast and J-lens vectors.} The Qwen3-14B contrast is fitted on 19 prompts (GSM8K and BBH), the Qwen3-8B and Qwen3-4B contrasts and the gpt-oss-20b contrast behind the signed fits on the same 891 prompts (288 GSM8K, 120 MATH-500, 251 BBH
tracking-shuffled-objects, 232 BBH logical deduction) whose Qwen3-8B thinking sample was correct; none is an evaluation item. For Qwen3-4B, $H_{15} = 45.12$. Vectors
whose centered norm falls below the 0.5th percentile over $E$ are dropped, leaving 149{,}431 to 149{,}677 of 151{,}936 rows per layer. The J-space component captures 15.7\% of the contrast's squared norm at Qwen3-14B
layer 17 and 21.9\% at layer 28. The same 25-vector fit, applied to a random target, captures 5.2\% and 6.7\% of a random isotropic vector and
84\% and 27\% of a random vector pulled back through the lens ($J_L^{\top}z$), which lies in the lens's range by construction.

\paragraph{Generation and hand-off.} Outputs are sampled in Hugging Face \texttt{transformers} (bf16; \citealp{transformers}). Outputs still running at 2{,}048 tokens (8B, 4B) or 4{,}096 tokens (14B) are finished in vLLM from their exact token prefix
with the same sampling parameters, up to the 40{,}960-token context; an output that reaches the context limit is incorrect. vLLM
re-prefills the prefix without the write. On the Qwen3-8B confirmation rescue items this affects 98\% of the $\dJ$ outputs, 81--84\% of the non-J-space and contrast outputs, and 23--33\% of the unsteered and random-control outputs. In the text generated after the hand-off, 82\% of the handed-off $\dJ$ rescue outputs on
Qwen3-14B (72 of 88) and 75\% on Qwen3-8B (133 of 177) are non-degenerate with at least three self-check markers (as in
\cref{tab:main}), against 1 of 5 and 0 of 41 handed-off non-thinking outputs and 94\% of thinking outputs after the same token. An exploratory check re-created the steered cache for 40 handed-off outputs and kept the write: accuracy
did not change (0.775 vs.\ 0.750, $+0.025$ [$-0.075$, $+0.125$]) but continuations were longer (median per-output ratio 1.44), so steered token counts are lower bounds.

\paragraph{Loop rules.} A degenerate output is scored incorrect. The loop rule stops only repetition loops: an 8-gram occurring 25
times within 1{,}000 tokens, a 32-token passage occurring 10 times within 4{,}000 tokens, a counting loop (at least 50 consecutive
integers in the last 2{,}000 characters), or at most 3 distinct tokens among the last 200. The Qwen3-8B confirmation used an earlier whole-output rule (any 8-gram 25 times anywhere in the output), which also cut long, correct
reasoning: it scores thinking at 0.475 on the confirmation items against 0.883 under the loop rule. The Qwen3-14B studies stop an output at 4{,}096 tokens if any 8-gram has occurred 25 times or its last 200 tokens hold at most 3 distinct tokens.

\paragraph{Scoring.} Every prompt asks the model to end on a line ``FINAL ANSWER: $\langle$answer$\rangle$''. The Qwen3-8B and
Qwen3-4B scorer reads the text after the last such marker (falling back to the last \verb|\boxed{}| value or an ``answer is''
phrase), compares MATH answers as unordered lists, as canonical \LaTeX{} strings after mapping Unicode math, and by a restricted
numeric check, and requires multiple-choice answers to name exactly one option. The Qwen3-14B studies used a stricter
matcher. Re-scored with the 8B scorer, all 23
14B primary comparisons keep their sign and significance. Almost all disagreements between the stricter matcher and the
8B scorer are equivalent forms that only the 8B scorer
credits (an outcome-blind sample of 30 read by hand was all correct). Under the stricter matcher, 2 of the 24 primary
comparisons of the nine Qwen3-8B and 4B studies change their conclusion: a hand-written word list (\cref{app:transfer}) against its random J-lens vectors ($p = .047$ becomes $p = .12$), and
the non-inferiority of the readable vectors, whose interval misses the 0.10 margin by 0.006. The guard criterion of the two
everyday-question studies (\cref{app:prompts}) also fails under it, on guard outputs that were all read by hand as correct. Claimed solutions of rescue items were read by hand in every study (all of them, or 20 per write).
A more lenient reader, which also takes the value on the line after a ``Final Answer'' heading or after a quoted placeholder marker,
keeps a leading minus sign, and maps an option letter to its option, moves 762 of 97{,}243 scored Qwen3-8B and Qwen3-4B outputs (0.8\%)
from wrong to correct and none the other way. It changes none of the 24 primary
comparisons; in the later pre-specified OlympiadBench rerun it changes one (\cref{app:olympiad}). Under it, the readable part falls short of the full write on the second set of fresh problems of \cref{app:fresh} ($-0.063$ [$-0.122$, $-0.004$]).

\subsection{Qwen3 confirmations}
\label{app:confirm}
\paragraph{Selection.} On Qwen3-14B two configurations were fixed on the 43 development items by the following rule: the most
accurate configuration that beats both random controls ($p < 0.1$) with at most 5\% loops, and the most token-efficient one with at
least 80\% of its accuracy. On Qwen3-8B, the screened MATH items (levels 4--5) were split in a fixed hash order of the item ids
before any steered generation into a
development and a confirmation set of 60 rescue + 30 guard items each. The same rule applied, but its 5\% cap excluded every configuration, because the unsteered model itself had 15 degenerate outputs of 120, so the cap was relaxed to the unsteered rate plus 5 points (21 of 120).

\paragraph{Qwen3-14B, confirmation on untouched items.} Both selected configurations were run once on the 90 untouched items $\times$ 2 seeds. Each $\dJ$ configuration beats its random J-lens vectors and random direction by $+0.533$ to $+0.575$ (all four Holm $p < 10^{-4}$). The first ($\dJ$, layer 17, $f = 1.6$) is the Qwen3-14B row of \cref{tab:main}; the second ($\dJ$, layer 17, decaying linearly from $f = 1.2$: $f = 1.2\,(1 - s/33)$ at step $s$ for steps 0--32) solves 80 of 120 rescue outputs. All 301
correct outputs of the steered writes and controls on the 58 MATH rescue items were checked by hand.

\paragraph{Qwen3-8B, confirmation on untouched items.} The selected configuration (layer 15, $f = 1.6$, steps 0--8) was run once on
the 90 confirmation items $\times$ 3 seeds. Under the whole-output rule fixed before the run, $\dJ$ solves 0.567 of rescue items and beats random J-lens vectors by $+0.439$ [0.350, 0.533] and the random direction by
$+0.406$ [0.317, 0.494] (both Holm $p < 10^{-4}$).
With every output stopped only on repetition loops, and the 189 outputs previously cut by the whole-output rule continued exactly as
the protocol would have, $\dJ$ solves 0.700 of rescue items. It still exceeds random J-lens vectors ($+0.572$ [0.489, 0.656]), a random direction ($+0.522$ [0.439, 0.606]; both Holm
$p < 10^{-4}$), and the non-J-space component ($+0.317$ [0.228, 0.400]). The contrast write solves 0.617 (secondary comparison: $\dJ$ minus it $+0.083$ [$-0.011$, $+0.178$], $p = 0.11$). Pooled over the eleven Qwen3-8B runs that have this write and an unsteered arm on MATH guard items (870 item--seed pairs on 120 items; item bootstrap), the guard change is $-0.059$ [$-0.095$, $-0.025$].

\paragraph{Qwen3-4B.}
\label{app:4b}
The same procedure was run, unchanged, on Qwen3-4B (its own contrast and lens; layer 15, $f = 1.6$,
steps 0--8) on 81 held-out MATH items $\times$ 2 seeds, which carry Qwen3-8B's rescue and guard labels. $\dJ$ scores 0.796 against 0.599 non-thinking, 0.574 for random J-lens vectors, and 0.623 for a random direction ($+0.222$ [0.130,
0.309] and $+0.173$ [0.086, 0.259], Holm $p \leq 2 \times 10^{-4}$). The non-J-space component scores 0.747, and
thinking 0.907 at a median of 3{,}073 tokens against 827 for $\dJ$.

\paragraph{Qwen3-14B at the write's layer.} A run fixed in writing before it started compares the Qwen3-14B write with the contrast $r_{17}$ and the non-J-space component $r_{17} - \dJ$ at the same layer and steps, each at the dose chosen on the 43 development items ($f = 0.8$ and $f = 1.6$), on the 60 rescue and 30 guard confirmation items with three fresh seeds. Rescue accuracy is 0.728 for the write, 0.733 for the contrast, and 0.706 for the non-J-space component (unsteered: 0.139). Neither primary difference is significant ($-0.006$ [$-0.078$, $+0.072$] and $+0.022$ [$-0.061$, $+0.106$]), and both are equivalent within the margin of 0.10 fixed before the run (two one-sided tests, $p = 0.010$ and $p = 0.036$); guard accuracy is 0.956 for all three. Under the whole-output rule the three solve 0.528, 0.578, and 0.572, and equivalence is not shown ($p = 0.117$ and $p = 0.111$).

\subsection{Pre-specified confirmation on new problems (Qwen3-8B)}
\label{app:prespec}
\paragraph{Design.} The items, arms, five primary tests, and analysis of this run were fixed in writing before any of its items was screened, and every arm ran in one vLLM engine that applies the write itself, so no output passes through the hand-off of the earlier runs. The new MATH problems are the first 150 rescue problems (0 of 4 non-thinking samples correct, no thinking screen) and 100 guard problems (4 of 4 correct), in a fixed hash order, among the 1{,}389 MATH level 4--5 training problems that appear in no earlier item list; the 200 recent competition problems, from MathArena (153) \citep{matharena} and BeyondAIME (47) \citep{beyondaime}, were taken without a screen and used in no earlier Qwen3-8B experiment, and 59 come from contests held after Qwen3's release. The arms (three fresh seeds) are non-thinking; the $\dJ$ write of \cref{tab:main}, unchanged; the contrast write at layer 15 at its best dose ($f = 0.8$); the readable part, the four readable J-lens vectors at their size inside $\dJ$ (\cref{app:fresh}); a fixed opener, the nine tokens ``Okay, let me try to figure this.'' (the most common opening of the $\dJ$ write's outputs on the Qwen3-8B confirmation items) prefilled with no write; replay, each $\dJ$ output's own first nine generated tokens prefilled with no write; random J-lens vectors at equal norm; thinking cut at 4{,}096 tokens and then forced to answer; and thinking. The five primary tests are paired sign-flip tests, Holm-corrected at 0.05, under the loop rule.

\begin{table}[!htbp]
\centering
\small
\caption{Pre-specified Qwen3-8B confirmation (three seeds; thinking on the competition problems, one seed). Rescue, Guard: accuracy on the 150 and 100 new MATH problems. Tokens: median generated tokens (rescue problems; competition problems). Comp.: accuracy on the 200 recent competition problems.}
\label{tab:prespec}
\begin{tabular}{lrrrrr}
\toprule
& Rescue & Guard & Tokens & Comp. & Tokens \\
\midrule
Non-thinking & .084 & .960 & 1{,}048 & .137 & 1{,}285 \\
$\dJ$ write & .398 & .873 & 6{,}057 & .428 & 9{,}042 \\
Readable part & .378 & .937 & 5{,}125 & -- & -- \\
Contrast write & .384 & .880 & 6{,}575 & -- & -- \\
Fixed opener & .267 & .960 & 3{,}099 & .342 & 4{,}636 \\
Replay & .258 & -- & 2{,}589 & -- & -- \\
Random J-lens vectors & .093 & .693 & 741 & -- & -- \\
Thinking, cut at 4{,}096 & .300 & .990 & 4{,}901 & -- & -- \\
Thinking & .504 & .983 & 8{,}837 & .585 & 13{,}792 \\
\bottomrule
\end{tabular}
\end{table}

\paragraph{Primary tests.} All five hold (\cref{tab:prespec}). On the rescue problems the write beats non-thinking ($+0.313$ [0.251, 0.376]), the fixed opener ($+0.131$ [0.082, 0.180]), and random J-lens vectors ($+0.304$ [0.240, 0.371]); the readable part is within the 0.10 margin of the full write ($-0.020$ [$-0.062$, $+0.022$]); and on the competition problems the write beats non-thinking ($+0.292$ [0.240, 0.343]); Holm $p \le 10^{-4}$ for each. For each test, the first 20 claimed gains in a fixed hash order were read by hand: 97 of the 100 are genuine.

\paragraph{Further comparisons fixed before the run.} The contrast write at its best dose is equivalent to the $\dJ$ write within 0.10 ($-0.013$ [$-0.058$, $+0.033$]; two one-sided tests, $p < 10^{-3}$). The write beats the replay of its own first nine tokens ($+0.140$ [0.091, 0.189]). Guard accuracy changes by $-0.087$ [$-0.133$, $-0.043$] under the write and by $-0.023$ [$-0.063$, $+0.017$] under the readable part. Against thinking cut at 4{,}096 tokens, the write gains $+0.098$ [0.038, 0.158] on the rescue problems and loses $0.117$ [0.080, 0.157] on the guard problems; over all 250 problems the two are level ($+0.012$ [$-0.029$, $+0.055$]). On the competition problems, the write's gain over non-thinking is $+0.350$ [0.249, 0.452] on the 59 problems from contests after Qwen3's release and $+0.267$ [0.210, 0.326] on the other 141.

\paragraph{Generated tokens.} These ratios were computed after the run from its stored outputs (bootstrap intervals over problems). Over the 250 MATH problems, the write uses 0.69 [0.66, 0.72] times thinking's generated tokens and gives 1.22 [1.14, 1.31] times as many correct answers per token, at 0.108 lower accuracy, and on the competition problems 0.68 [0.64, 0.72] times at 0.157 lower accuracy. Thinking cut at 4{,}096 tokens is cheaper than the write at level accuracy: the write uses 1.36 [1.24, 1.48] times its tokens and gives 0.75 [0.68, 0.82] times as many correct answers per token.

\paragraph{The write under thinking's token budget.} A further run, whose arms and two primary tests were fixed in writing before it ran, gives the write the budget of budgeted thinking on the same 250 MATH problems and three seeds: an output of the $\dJ$ write, or of its readable part, that has not ended after 4{,}096 generated tokens gets the sentence that forces budgeted thinking to answer appended (without the tag that closes thinking) and continues without a write, and is compared with the stored outputs of thinking cut at 4{,}096 tokens. Neither primary test finds a difference in accuracy from thinking cut at 4{,}096 tokens (0.576): the capped write solves 0.565 ($-0.011$ [$-0.047$, $+0.025$]) and the capped readable part 0.585 ($+0.009$ [$-0.024$, $+0.043$]; Holm $p = 1.0$ for both). Under the two other readings fixed before the run, the lenient reader of \cref{app:details} gives $+0.028$ [$-0.004$, $+0.060$] and $+0.047$ [0.016, 0.079] (Holm $p = 0.012$), and the whole-output rule gives $-0.040$ [$-0.075$, $-0.005$] (Holm $p = 0.064$) and $-0.021$ [$-0.053$, $+0.011$]. The capped write generates 1.15 [1.05, 1.24] times the tokens of capped thinking and gives 0.86 [0.78, 0.94] times as many correct answers per token. In a blind language-model reading of both first-seed outputs on the first 20 problems credited by the scorer only to the capped write and the first 20 credited only to capped thinking, all 40 credited outputs read as correct, and 10 of the 20 capped-write and 1 of the 20 capped-thinking outputs marked wrong state the reference answer.

\subsection{Comparison with forcing ``Okay''}
\label{app:okay}
On the Qwen3-8B confirmation items (60 rescue + 30 guard; 2 fresh seeds), forced ``Okay'' with thinking capped at a budget $B$ and followed by a forced exit solves 0.492 of rescue items (median 4{,}524 tokens) against 0.667 for $\dJ$ (5{,}675; $+0.175$ [0.067, 0.292], $p = 0.006$); $B = 3{,}569$ is $\dJ$'s median total length over all items, fixed before generating the baseline. On the 43 Qwen3-14B development items (\cref{tab:itemsets}; 2 seeds; $B = 533$, the median length of $\dJ$ at layer 28), it scores 55/86 and $\dJ$ 57/86 at a similar cost ($+0.023$ [$-0.081$, $+0.128$], $p = 0.83$); in the other comparison fixed before the run, the layer-17 write at $f = 1.2$ scores 74/86 against the same arm ($+0.221$ [0.093, 0.349], Holm $p = 0.005$), at a median of 866 against 670 generated tokens.

\subsection{Replication on separate hardware and published baselines}
\label{app:replication}
One of the authors ran Qwen3-8B on 81 held-out math items $\times$ 2 seeds on separate hardware, with the same code package (no vLLM
hand-off; whole-output rule). On these items the contrast write (layer 25, $f = 0.8$, steps 0--32) gives $+17.9$ points (95\% CI [10.5, 25.9]), and in a second run $+15.4$
[7.4, 24.1] over an equal-norm random direction ($p = 0.001$).
Adaptations of four published methods, each tuned over six configurations (two layers, three doses) on 85 calibration items, give no gain on the 81 items: \citet{he2026} (dense variant) $-7.4$ ($p=0.02$),
CAA \citep{caa} $-2.5$, ASC \citep{asc} $-1.2$, backtracking vector \citep{venhoff2025} $-1.2$.
The replication runs use a
prompt-end norm unit for $f$: if $H_L^{\mathrm{prompt}}$ and $H_L^{\mathrm{cont}}$ are the prompt-end and continuation medians,
the equivalent continuation dose is $f_{\mathrm{cont}}=f_{\mathrm{prompt}}H_L^{\mathrm{prompt}}/H_L^{\mathrm{cont}}$.
For the contrast write at layer 25, $f = 0.8$ in the prompt-end unit is about $f = 0.64$ in the continuation unit.

\subsection{Readable J-lens vectors}
\label{app:fresh}
\paragraph{Qwen3-8B.} The 25 layer-15 J-lens vectors were labeled before the study by a language model given no other context: it saw only the tokens, the criterion, and calibration examples, and marked 4 as readable reasoning or self-talk words. The readable
part holds 22\% of the coefficient mass but 77.6\% of the norm of $\dJ$, so written alone at the full norm it is overdriven 1.29 times; each part was therefore also
added at its size inside $\dJ$, an arm fixed before the run (\cref{tab:readable8b}; the 25 tokens are listed in \cref{tab:tokens25}). Written alone at the full norm, the readable part falls short of the full write ($-0.233$ [$-0.358$, $-0.108$]; a secondary comparison set before the run).
\begin{table*}[t]
\centering
\small
\caption{The 25 J-lens vectors of two fits, ordered by fitted coefficient: Qwen3-8B layer 15 (its confirmed write) and Qwen3-14B
layer 28. Share: percent of the fit's summed coefficients, rounded. $^{\dagger}$: rated readable
(Qwen3-8B: the four-vector part of \cref{tab:readable8b}; Qwen3-14B layer 28: the eight tokens of the readable split in \cref{app:fresh}). \textvisiblespace: leading
space. Tokens in scripts that the paper's fonts do not cover are given by script and token id.}
\label{tab:tokens25}
\begin{tabular}{lrlr}
\toprule
\multicolumn{2}{c}{Qwen3-8B, layer 15} & \multicolumn{2}{c}{Qwen3-14B, layer 28} \\
\cmidrule(lr){1-2}\cmidrule(lr){3-4}
Token & Share & Token & Share \\
\midrule
\texttt{\textvisiblespace{}pensar} & 6.9$^{\dagger}$ & \texttt{maybe} & 6.4$^{\dagger}$ \\
\ja{んです} & 6.6$^{\dagger}$ & \texttt{,I} & 6.3$^{\dagger}$ \\
(Hebrew 140858) & 6.0 & \zh{嗯} & 6.1$^{\dagger}$ \\
\texttt{trying} & 5.8$^{\dagger}$ & \texttt{\textvisiblespace{}trying} & 5.6$^{\dagger}$ \\
\zh{柘} & 4.6 & \texttt{\textvisiblespace{}tricky} & 4.3$^{\dagger}$ \\
\texttt{\textvisiblespace{}imshow} & 4.5 & (Hebrew 130015) & 4.2 \\
(Cyrillic 137901) & 4.5 & \texttt{\textvisiblespace{}?>"></} & 3.9 \\
\texttt{ERN} & 4.5 & \texttt{\textvisiblespace{}Jose} & 3.9 \\
(Cyrillic 143172) & 4.4 & \texttt{Alright} & 3.9$^{\dagger}$ \\
\texttt{);;\textbackslash{}n} & 4.3 & \zh{可怕的} & 3.8 \\
\texttt{ITableView} & 4.1 & \texttt{PubMed} & 3.8 \\
\ja{いろいろ} & 3.8 & \texttt{\_SORT} & 3.8 \\
\textvisiblespace{}Ph\d{a}m & 3.7 & \texttt{\textvisiblespace{}vraiment} & 3.7 \\
(Latin letter 147601) & 3.6 & (Korean 144749) & 3.6 \\
\texttt{Haz} & 3.6 & (Hebrew 138127) & 3.6 \\
\zh{杼} & 3.4 & \texttt{\textvisiblespace{}redo} & 3.6$^{\dagger}$ \\
\ja{決定} & 3.2 & \texttt{\_numero} & 3.5 \\
\texttt{ponsored} & 3.2 & \ja{色々} & 3.4 \\
\zh{妈} & 3.1 & \texttt{.hstack} & 3.4 \\
\texttt{ARCH} & 3.1 & \ja{というのが} & 3.4$^{\dagger}$ \\
\texttt{\textvisiblespace{}Shack} & 2.9 & \zh{进来} & 3.4 \\
\ja{じゃない} & 2.9$^{\dagger}$ & (Korean 150958) & 3.4 \\
(Thai 127362) & 2.7 & \textsterling{}o & 3.3 \\
\zh{这个名字} & 2.5 & \texttt{.Dao} & 3.2 \\
\zh{的话题} & 2.1 & \texttt{\textvisiblespace{}cosas} & 2.7 \\
\bottomrule
\end{tabular}
\end{table*}
\begin{table}[h]
\centering
\small
\caption{Qwen3-8B, the layer-15 $\dJ$ split into 4 readable and 21 other vectors (confirmation items, 60 rescue + 30 guard $\times$ 2
fresh seeds; steps 0--8). Size in $\dJ$: each part at its size inside $\dJ$, so the two add up to the full write; full norm: each part
alone at the full write's norm. Other J-lens vectors: 4 of the 21 other fitted vectors, drawn per item; random J-lens vectors: drawn per item from the eligible vocabulary.}
\label{tab:readable8b}
\begin{tabular}{lrr}
\toprule
& Rescue & Guard \\
\midrule
Non-thinking & 0.125 & 1.000 \\
Full $\dJ$ (25 vectors) & 0.700 & 0.883 \\
Readable part (4 vectors), size in $\dJ$ & \textbf{0.708} & 0.983 \\
Other part (21 vectors), size in $\dJ$ & 0.192 & 0.983 \\
Readable part, full norm & 0.467 & 0.967 \\
Other part, full norm & 0.175 & 0.933 \\
4 random J-lens vectors, readable coefficients & 0.192 & 0.700 \\
21 random J-lens vectors, other coefficients & 0.125 & 0.683 \\
4 other J-lens vectors, readable coefficients, full norm & 0.175 & 0.800 \\
\bottomrule
\end{tabular}
\end{table}
In the family (Holm over three), written at the full norm, the readable part beats the other part by $+0.292$ [0.175,
0.408] (Holm $p = 0.0002$) and its own random J-lens vectors by $+0.275$ [0.150, 0.392]; the other part does not beat its random J-lens vectors
($+0.050$ [$-0.033$, $+0.133$]).
A replication with three fresh
seeds gives 0.700 for the readable part, 0.683 for the full write, and 0.111 unsteered; readable minus full is $+0.017$ [$-0.072$,
$+0.106$] (non-inferior at a 0.10 margin, Holm $p = 0.0072$).

\paragraph{Qwen3-14B.} The 25 vectors of the layer-28 fit were split before the run, by a language model that had seen earlier
results, into 8 readable reasoning or self-talk tokens (marked in \cref{tab:tokens25}) and 17 others, each written on the 43 development items (\cref{tab:itemsets}) $\times$ 2 seeds.
Alone at the full norm, the readable part solves 53/86 and the other part 31/86 (readable vs.\
other: $+0.256$ [0.105, 0.407], Holm $p = 0.006$; other vs.\ its random J-lens-vector control: $+0.093$, not significant). At its size inside $\dJ$ (a follow-up on the same items, not a fresh confirmation), the readable vectors fall short of the full direction (47/86 vs.\ 60/86; $-0.151$ [$-0.279$,
$-0.023$], Holm $p = 0.040$) while staying far above non-thinking (11/86).

\paragraph{Fresh problems (Qwen3-8B).}
On the first set of 90 fresh problems (screened only with two non-thinking samples; three seeds; \cref{tab:tokens}), the readable part solves 0.426 and the full J-space component 0.407 (readable vs.\ full
within $\pm 0.10$); at the contrast coverage of $\dJ$'s 25 vectors, the pursuits over plain unembedding rows (51 vectors) and over random unit vectors (57) solve less than $\dJ$
($+0.107$ [0.044, 0.170], $p = 0.001$, and $+0.133$ [0.067, 0.204], $p < 10^{-3}$; a secondary comparison set before the run). Of the three primary comparisons, fixed before the run with a Holm correction, the readable part beats the other part ($+0.244$ [0.152, 0.333], Holm $p < 10^{-4}$), while $\dJ$ does not significantly beat the pursuits at 25 vectors each ($+0.056$ [0.007, 0.107], Holm $p = 0.086$, over unembedding rows; $0.000$ [$-0.052$, $+0.052$] over random unit vectors).
A second test on the second set of 90 fresh problems, screened only with four non-thinking samples (three seeds), repeats both comparisons with
the same directions: the unsteered model solves 0.041, the full $\dJ$ 0.430, the readable part 0.381, and the other part 0.115
(readable minus other $+0.267$ [0.189, 0.348], Holm $p < 10^{-4}$; readable minus full $-0.048$ [$-0.107$, $+0.011$]), and at the same
contrast coverage $\dJ$ leads the fits over unembedding rows and random vectors (0.233 and 0.215) by $+0.196$ [0.122, 0.270]
and $+0.215$ [0.137, 0.296] (Holm $p < 10^{-4}$).
On Qwen3-4B (the direction of \cref{app:4b}; 90 fresh problems screened only with four non-thinking samples, three seeds), at the same contrast coverage (43 and 38 vectors) the fits over unembedding rows and random vectors
solve 0.104 and 0.200, against 0.263 for $\dJ$ and 0.059 unsteered ($+0.159$ [0.089, 0.230] and $+0.063$ [0.007, 0.122],
Holm $p \leq 0.046$).

\paragraph{Text cues (Qwen3-8B).}
On the first set of fresh problems, in a separate run with three fresh seeds, the write (0.411) beats starting the answer with ``Okay,'' (0.241) and with the lens readout's thinking words as text (``Maybe,
yeah'', 0.156) by $+0.170$ [0.100, 0.244] and
$+0.256$ [0.174, 0.337] (Holm $p < 10^{-4}$), and the readout words as text do not beat no steering (0.144; $+0.011$, Holm $p = 0.79$).
Guard accuracy changes by $-0.10$ [$-0.22$, $+0.01$] under the write and by $+0.06$ and $-0.04$ under the two text cues.

Of 117 claimed solutions of the readable-split run and its replication (57 and 60) read by hand, all are genuine, and every
discordant pair of the Qwen3-14B split was checked by hand. Of the sampled solutions, 6 of 140 (first fresh set), 19 of 140 (second, where 139 of the 140 give the reference answer; one of 20 for $\dJ$), 12 of 100 (Qwen3-4B; 2 of 20 for $\dJ$), and 6 of the 40 text-cue solutions (none of the write's 20) reach the reference answer for a wrong reason.

\subsection{Non-mathematical and few prompts (Qwen3-8B)}
\label{app:prompts}
The contrast set was 100 everyday questions from \texttt{databricks-dolly-15k} \citep{dolly}
(questions with digits or mathematical, logic, puzzle, or code keywords removed), and the J-space component was fitted
exactly as for the math vector and written in the Qwen3-8B confirmation configuration (layer 15, $f = 1.6$, steps 0--8) on
the Qwen3-8B confirmation items (60 rescue + 30 guard) with 4 fresh seeds. The two fits share one of their 25 vectors.
\begin{table}[h]
\centering
\caption{Qwen3-8B, 60 rescue + 30 guard items $\times$ 4 seeds, scored with the loop rule. The question-built $\dJ$ beats its random J-lens vectors by $+0.621$
[0.537, 0.704] and non-thinking by $+0.567$ [0.487, 0.646] (Holm $p < 10^{-4}$). For both sources the J-space component beats the contrast write at the
same norm and schedule (math: $+0.204$ [0.125, 0.283], $p < 10^{-4}$; questions: $+0.088$ [0.017, 0.158], $p = 0.021$; under the whole-output
rule $p = 0.06$ and $p = 0.13$).}
\label{tab:prompts8b}
\begin{tabular}{lr}
\toprule
Direction (layer 15) & Rescue \\
\midrule
Non-thinking & 0.142 \\
$\dJ$ from math problems & 0.721 \\
$\dJ$ from everyday questions & \textbf{0.708} \\
Contrast write, everyday questions & 0.621 \\
Contrast write, math problems & 0.517 \\
Random J-lens vectors (question-built weights) & 0.087 \\
Random direction & 0.192 \\
\bottomrule
\end{tabular}
\end{table}
A second run refitted the pursuit on $n = 1$, 5, and 20 of the 100 questions (two
subsets per $n$, pooled; 2 fresh seeds); $J_n$ ``works'' if it beats both the unsteered
model and random J-lens vectors (Holm over the three $n$) and the lower bound of its guard change stays above $-0.10$. Every $J_n$ beats both controls (0.658, 0.696, and 0.713 against 0.108 and 0.100; Holm $p < 10^{-4}$); the guard changes for $n = 1$ and 5 are $-0.075$ [$-0.167$, $+0.017$] and
$+0.017$ [$-0.042$, $+0.083$], so the smallest $n$ that works is five.

\subsection{Transfer between model sizes}
\label{app:transfer}
Each source model's 25 token ids and coefficients were rebuilt as the target model's J-lens
vectors and written with the target's own layer, dose, and window, on the target's confirmation items (rescue items: 60 on Qwen3-8B and Qwen3-14B; all 81 held-out items on Qwen3-4B); the six transfer cells were tested
against the unsteered model with Holm correction. Each target's own direction beats no steering ($+0.154$, $+0.508$, and $+0.600$ on Qwen3-4B, 8B, and 14B, on this run's fresh seeds), so every column can detect a transfer.
Into Qwen3-8B, the transfer from 14B gives $+0.550$ [0.433, 0.658], $+0.042$ [$-0.050$, $+0.133$] over Qwen3-8B's own direction, and from 4B $+0.408$ [0.300, 0.517] (hand audit of 20 correct outputs per cell: 18/20 and 20/20 genuine); the cells into Qwen3-4B and Qwen3-14B give $-0.025$ to $+0.042$.
A fixed-direction experiment agrees. On the Qwen3-8B confirmation items (the 2 seeds of \cref{app:okay}; steps 0--32), Qwen3-14B's
layer-17 J-space component, rebuilt in Qwen3-8B's lens at layer 15, solves 0.733 of rescue items against 0.108
non-thinking ($+0.642$ [0.533, 0.742] over random J-lens vectors).
A hand-written list of thinking words (``maybe'', ``hmm'', ``wait'', \ldots) at layer 25 solves 0.092 and lowers guard accuracy to
0.217 (non-thinking 0.933).

\subsection{Lens readouts across models}
\label{app:readouts}
These comparisons are exploratory. A list of 63 thinking words in English and other languages (``okay'', ``wait'', ``maybe'', ``hmm'', ``let's'',
\zh{嗯}, \zh{等等}, ``pensar'', \ldots) was fixed before these readouts were read, and 20 random
isotropic directions per model, read as in \cref{sec:method}, give a base rate. Through the lens, the directions written on Qwen3.5-9B and Qwen3.6-27B (contrasts from 48 AIME-style prompts) read as ``somebody'',
``somehow'', ``whatever'', ``maybe'', ``probably'', and the Qwen3.5-4B J-space component reads as topic words (``context'', ``questions'',
``backstory'', ``quiz''). In the top 100 of the
readout, the thinking-mode contrast of Qwen3 at the steering layers has 9--16 of the words (random directions at most 3), the directions written on Qwen3.5-9B and Qwen3.6-27B 5 each
(random at most 3 and 4), and the Qwen3.5-4B J-space component none.

\subsection{Choice of layer and of the contrast window}
\label{app:layer}
\paragraph{Layers.} The first Qwen3-8B experiment wrote an earlier lens-based direction at six layers,
fitted on seven of eight development items and tested on the eighth. Layers 15 and 25 (42\% and 69\% of the depth) were kept as a middle and a late
candidate, and the Qwen3-14B layers 17 and 28 (43\% and 70\%) were fixed in advance as the same relative depths. On each model, the
layer and dose were then chosen on development items (\cref{app:confirm}).
On Qwen3-14B, the lens predicts the final state's measured change after a small push along the contrast closely at layer 28 (cosine 0.98, 0.73, and 0.75 on WikiText \citep{wikitext}, non-thinking replies, and thinking replies); at layer 17 it still
predicts the response on WikiText (0.97), but inside model replies the response depends on the context it lands in (0.42 and $-0.36$).

\paragraph{Contrast window.} The first Qwen3-8B experiment averaged the first 32 teacher-forced states of each
reply, and every later Qwen3 contrast kept this window. On the second set of 90 fresh problems (\cref{app:fresh}), none of the $\dJ$ writes built from 8 to 128 steps differs significantly from the 32-step write; the write built from whole replies solves 0.133 less than the 32-step write ([$-0.200$, $-0.067$], Holm $p = 0.001$
over the five builds).

\subsection{Write timing}
\label{app:window}
On development items (Qwen3-8B, 60 rescue items $\times$ 2 seeds; Qwen3-14B, 43 items $\times$ 2 seeds), extending the write from 9 to 33 steps leaves Qwen3-14B's accuracy flat to slightly higher with no rise in repetition loops (1 of 86
at the longest window), while on Qwen3-8B it lowers accuracy under the whole-output rule (0.758 to 0.583), an upper bound on the cost. The larger model tolerates a longer write; the smaller one is safer switched
briefly.
A per-token controller, which at each step compares the state's lens coordinates with their thinking-mode average and writes a proportional correction, performs no better than unsteered generation or a random lens subspace of the same dose
(the controller and the random subspace both 0.360, unsteered 0.420, on 25 held-out items $\times$ 2 seeds, from a screen with two non-thinking samples); no early write was run
on these items.

\subsection{Prefix replay and prompt baselines (Qwen3-8B)}
\label{app:replay}
On the Qwen3-8B confirmation items (60 rescue + 30 guard) with three fresh seeds, in runs whose
comparisons and decision rules were fixed before they started, the first nine generated tokens of each $\dJ$ output of the readable-split replication
(\cref{app:fresh}) are forced, without the write (\emph{replay}) or with $\dJ$ written at the original nine positions
(\emph{re-creation}); one sentence is appended to the problem, the zero-shot phrase of \citet{kojima} (``Let's
think step by step.'') or ``Think step by step and check your work \ldots''; or, in a third run with three new seeds, a text opener is prefilled after the empty thinking block, with no write.
\begin{table}[h]
\centering
\caption{Prefix replay, prompt baselines, and text openers on the Qwen3-8B confirmation items (three fresh seeds per run). Unsteered
and $\dJ$: the readable-split replication's rows (\cref{app:fresh}).
Median tokens on rescue items; steered counts are lower bounds (hand-off).}
\label{tab:replay}
\begin{tabular}{lrr}
\toprule
Arm & Rescue accuracy (loop rule) & Median tokens \\
\midrule
Unsteered & 0.111 & 1{,}253 \\
$\dJ$, layer 15 & 0.683 & 4{,}844 \\
Replay of the first nine tokens, no write & 0.500 & 3{,}334 \\
Replay, $\dJ$ re-created & 0.700 & 5{,}178 \\
\midrule
\multicolumn{3}{l}{vLLM only} \\
Unsteered & 0.133 & 1{,}180 \\
Unsteered, non-thinking sampling & 0.106 & 1{,}246 \\
``Let's think step by step.'' & 0.133 & 1{,}239 \\
``Think step by step and check your work \ldots'' & 0.111 & 1{,}479 \\
\midrule
\multicolumn{3}{l}{Text openers, no write (vLLM only, three new seeds)} \\
Unsteered & 0.128 & 1{,}362 \\
``Okay, let me try to figure this.'' & 0.572 & 3{,}904 \\
``Okay, so I need to solve this problem'' & 0.489 & 2{,}973 \\
Each item's own thinking opener & 0.444 & 2{,}488 \\
``Let's think step by step.'' as the answer's start & 0.144 & 1{,}270 \\
\bottomrule
\end{tabular}
\end{table}
Replay alone solves 0.500 of the rescue items, $+0.389$ [0.306, 0.472] over unsteered (Holm $p < 10^{-4}$), and carries 0.66 [0.52, 0.82] of the re-created write's gain; re-creation reproduces the
original write ($+0.017$ [$-0.061$, $+0.089$]). Neither
instruction rescues (0.000 [$-0.050$, $+0.056$] and $-0.022$ [$-0.078$, $+0.033$]
against the unsteered arm in the same engine), and the non-thinking sampling settings of Qwen3's model card (temperature 0.7, top-$p$ 0.8,
top-$k$ 20) do not change unsteered generation ($-0.028$
[$-0.095$, $+0.039$]). The three openers are far above unsteered (Holm $p < 10^{-4}$), and the write leads the fixed opener by $+0.111$ [0.039,
0.183] (Holm $p = 0.007$) and each item's own opener by $+0.239$ [0.144, 0.333]. The self-check share of \cref{tab:main} is 0.556 for replay, 0.917 for
re-creation and for the original write, and 0.744, 0.544, and 0.406 for the three openers. On Qwen3-14B (the 60 rescue confirmation items, three fresh seeds, fixed before the run), the write solves 0.728, a replay of each steered output's write-window tokens without the write 0.583, and the most frequent opening sentence of the steered outputs, forced for every item, 0.450 (unsteered: 0.139); the write leads by $+0.144$ [0.056, 0.239] and $+0.278$ [0.172, 0.383].

\subsection{Contrast dose at the same layer, and natural-size controls for the readable part (Qwen3-8B)}
\label{app:dose}
On the items and seeds of \cref{tab:replay}, one run with comparisons and
decision rules fixed before it started wrote the layer-15 contrast on steps 0--8 at $f = 0.8$, 1.6, 2.4, and 3.2, which solve 0.750, 0.556, 0.306, and 0.411 of the rescue items against 0.683 for $\dJ$ and 0.111 unsteered.
$\dJ$ leads the contrast at 2.4 and 3.2 ($+0.378$ and $+0.272$, Holm
$p < 10^{-4}$) and by $+0.128$ [0.022, 0.228] at $f = 1.6$, just short of the Holm threshold ($p = 0.051$), but not at $f = 0.8$ ($\dJ$ minus it $-0.067$ [$-0.150$, $+0.017$], $p = 0.15$), a dose chosen on these items and the lowest tested.
A second run, with comparisons and margin fixed before it started, wrote the contrast at $f = 0.8$ on the first set of 90 fresh rescue
problems (\cref{app:fresh}): it solves 0.396 against 0.407 for
$\dJ$ ($\dJ$ minus contrast $+0.011$ [$-0.037$, $+0.059$]), within
the 0.10 non-inferiority margin.
In the first run, four of the 21 other fitted
vectors, carrying the readable part's coefficients in permuted order at the readable part's size inside $\dJ$, solve 0.144, not distinguishable from
unsteered ($+0.033$ [$-0.044$, $+0.117$]), and the readable part (0.700) leads them by $+0.556$ [0.456, 0.650] ($p < 10^{-4}$).
A third run wrote the four non-readable J-lens vectors that a greedy nonnegative pursuit of $\dJ$ chose after excluding every token rated readable or borderline (cosine
0.589 with $\dJ$; the readable part: 0.649): they solve
0.344 against 0.700 for the readable part ($+0.356$ [0.256, 0.456], $p < 10^{-4}$) and beat unsteered and the coefficient control by $+0.233$ and $+0.200$ (Holm $p < 10^{-3}$), but this design
cannot separate readability from the lower alignment with $\dJ$.

\subsection{gpt-oss-20b: setup and selection}
\label{app:gptoss}
\label{app:gptoss-select}
Prompts use the harmony format, and generations are
continued without the write in vLLM up to 120{,}000 tokens. Rescue items: low effort wrong on all four samples and high effort right; guard items: low effort right on all four and high effort right.
Confirmation 1 draws from a pool of 422 competition problems never used before; confirmation 2 is disjoint from confirmation 1 and from the 48 problems the contrast is built from.
The 2{,}048-step window comes from earlier development runs; a later bf16 sweep on 171 rescue items from the development pool (4 seeds), where each longer window adds rescue up to 2{,}048 steps, kept it for confirmation 2. Layer 17 at $f = 0.2$, the best of seven settings of layer and $f$ on 26 rescue + 16 guard items (MXFP4, 2 seeds), was fixed for both confirmations.

\subsection{gpt-oss-20b: signed fits}
\label{app:gptoss-lens}
Signed orthogonal matching pursuit adds $\arg\max_{t \notin S} |\langle \hat a_t, \rho\rangle|$ at each step and refits unconstrained
least squares on the support, so the coefficients are signed. The 300-vector signed fits approximate the \emph{891-prompt contrast},
built as in \cref{alg:jsteer} from the 891 fit prompts of \cref{app:details}, over all eligible
vectors: with $u_t=\tilde W_U[t]-\bar{\tilde W}_{U,E}$, the main fit uses the J-lens vectors
$a_t=J_{17}^{\top}u_t$, the \emph{transposed-lens fit}, a coverage control, uses $J_{17}u_t$, and the \emph{random-target lens fit}
applies the same 300-vector fit to an isotropic random target. On the 90 rescue items of confirmation 1 (MXFP4, one fresh seed per GPU and run), the 25-vector nonnegative pursuit of \cref{alg:jsteer} reaches cosine 0.21 with the 48-item contrast and rescues 0.000, the 300-vector fits rescue 0.222 to 0.289, and the random-target lens fit 0.000 to 0.011.

\paragraph{Confirmation of the signed fits.}
\label{app:gptoss-lens-confirm}
The unchanged signed fits were re-tested on confirmation 2's 90 rescue + 30 guard items, which no signed
fit had seen, with three fresh seeds (MXFP4). Under the evaluation rule, a lens
direction is confirmed if it beats low effort by at least 0.10 (Holm over the two), beats the random-target lens fit by at least 0.10 with $p < 0.05$,
and keeps the guard within 0.10. The 48-item contrast write had to rescue first.
\begin{table}[h]
\centering
\caption{gpt-oss-20b, confirmation of the signed fits on confirmation 2's items, new to the signed fits (3 seeds, pooled over two GPUs; low effort and the contrast write are this run's arms, not the bf16 run of \cref{tab:gptoss-confirm}). Both signed fits are
confirmed (Holm $p = 2 \times 10^{-4}$; $+0.241$ and $+0.348$ over the random-target lens fit). Hand audit of 20 sampled solutions of the 300-vector fit: 17 derive the answer in the trace,
3 state a recalled or guessed value.}
\label{tab:gptoss-lens-confirm}
\begin{tabular}{lrrr}
\toprule
& Rescue & vs.\ low effort & Guard \\
\midrule
Low effort (unsteered) & 0.081 & -- & 0.967 \\
Contrast write & 0.504 & $+0.422$ [0.355, 0.493] & 1.000 \\
Signed fit, 300 vectors & 0.263 & $+0.181$ [0.119, 0.241] & 0.922 \\
Signed fit, transposed lens, 300 vectors & 0.370 & $+0.289$ [0.215, 0.367] & 0.911 \\
Random-target lens fit & 0.022 & $-0.059$ & 0.322 \\
\bottomrule
\end{tabular}
\end{table}

\subsection{gpt-oss-20b: effort settings}
\label{app:effort}
\begin{figure*}[t]
\centering
\includegraphics[width=\textwidth]{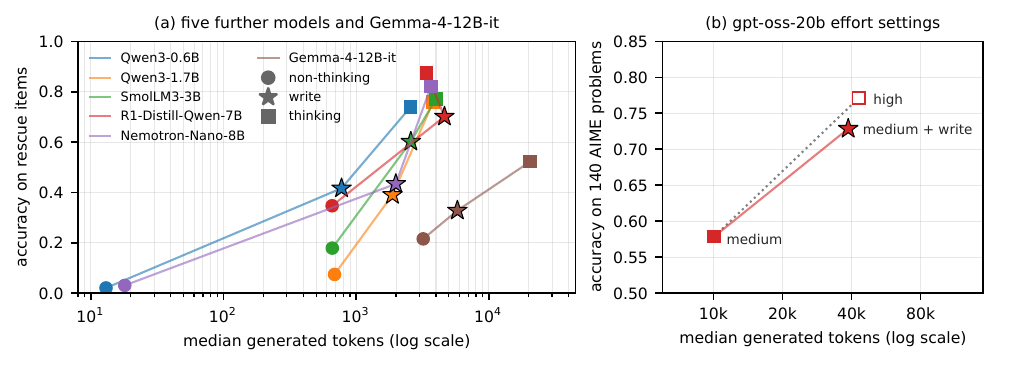}
\caption{Accuracy against median generated tokens for the models outside \cref{fig:tokens}. (a) Non-thinking (circle), the confirmed
contrast write (star), and thinking (square) on each model's own rescue items, three seeds (Gemma-4-12B-it's thinking: two fresh
seeds). (b) gpt-oss-20b on 140 AIME
problems, one seed: medium effort, medium effort with the write, and high effort (open square).}
\label{fig:tokens-more}
\end{figure*}

On the 140 AIME problems (one seed), the write added on top of the medium setting gains 28 problems and loses 7 (exact McNemar
$p = .0005$) and raises the median length from 10{,}079 to 38{,}683 tokens, against 43{,}043 for the high setting (\cref{fig:tokens-more}b). The high setting alone
is 4.3 points above medium with the write (19 problems vs.\ 13; $p = .38$). On the 17 problems from 2025--26, after the model's June 2024 knowledge
cutoff \citep{gptoss}, the write adds 17.6 points (4 gained, 1 lost). In a hand check of 8 of the 28 gained
problems (random, fixed seed), the write's answer is the reference answer in all 8.

\subsection{Five further models}
\label{app:broad}
\label{app:breadth}
The direction is the mean difference between thinking and
non-thinking states on five everyday questions at five depths (25--85\% of the layers), with each model's own non-thinking switch (the chat template's thinking flag for Qwen3 and SmolLM3, the
``detailed thinking off'' system prompt for Nemotron). A development sweep of 20 settings (depth $\times$ four
dose--window pairs, one seed) picks one write per model on a third of its rescue items; the confirmation runs on the other two thirds
with three fresh seeds. Items are MATH level 4--5 and AIME problems that the model solved with thinking and failed without it in a
one-sample screen; a fresh non-thinking sample solves some of them (from 2\% on Qwen3-0.6B to 35\% on
R1-Distill-Qwen-7B).
\begin{table}[!htbp]
\centering
\small
\setlength{\tabcolsep}{3pt}
\caption{Confirmation on held-out rescue items, three seeds. $L$, $f$, $w$: the layer, dose (relative to the layer's
median non-thinking state norm), and write window in decoding steps, selected on development items. Gap: gap closed (\cref{sec:setup}). Median tokens: non-thinking / write / thinking. All five meet the rule of \cref{sec:breadth} (Holm-adjusted $p < 10^{-4}$).}
\label{tab:broad}
\resizebox{\textwidth}{!}{%
\begin{tabular}{lrrrrrrrrlrrl}
\toprule
model & $L$ & $f$ & $w$ & $n$ & non-th. & random & write & thinking & write $-$ non-th.\ [95\% CI] & $-$ random & gap & median tokens \\
\midrule
Qwen3-0.6B & 11 & 0.8 & 9 & 64 & .021 & .141 & .417 & .740 & $+$.396 [$+$.312, $+$.484] & $+$.276 & 0.55 & 13 / 776 / 2{,}575 \\
Qwen3-1.7B & 7 & 0.8 & 9 & 76 & .075 & .057 & .390 & .759 & $+$.316 [$+$.232, $+$.399] & $+$.333 & 0.46 & 687 / 1{,}880 / 3{,}804 \\
SmolLM3-3B & 9 & 1.6 & 9 & 67 & .179 & .224 & .602 & .771 & $+$.423 [$+$.348, $+$.502] & $+$.378 & 0.71 & 661 / 2{,}585 / 3{,}984 \\
R1-Distill-Qwen-7B & 15 & 0.4 & 2{,}048 & 48 & .347 & .167 & .701 & .875 & $+$.354 [$+$.243, $+$.465] & $+$.535 & 0.67 & 659 / 4{,}632 / 3{,}398 \\
Nemotron-Nano-8B & 8 & 1.6 & 9 & 86 & .031 & .182 & .434 & .822 & $+$.403 [$+$.314, $+$.484] & $+$.252 & 0.51 & 18 / 1{,}991 / 3{,}666 \\
\bottomrule
\end{tabular}}
\end{table}
Of 20 randomly drawn outputs in which the write was right and
non-thinking generation wrong, 19 reach the reference answer where non-thinking generation gives a different value or loops; in one
(Qwen3-1.7B) non-thinking generation had the right value behind an invented option letter. Removing a leading letter in every output alike (post hoc) raises
Qwen3-1.7B's non-thinking accuracy from .075 to .474 and the write's from .390 to .772 but leaves the gain nearly unchanged ($+.316$ vs.\ $+.298$).

\subsection{Qwen3.5-4B, Qwen3.5-9B, and Qwen3.6-27B}
\label{app:qwen35}
\paragraph{Qwen3.5-9B.} The rescue items are 32 problems that the model failed on all four non-thinking samples and solved with
thinking. The write is a contrast write built as on gpt-oss-20b, at layer 13 ($f = 0.1$, 2{,}048 steps). With two seeds, it adds
$+9.4$ points [$0.0$, $+18.8$] ($p = .15$).
Non-thinking answers on the rescue items
have a median length of 11{,}205 tokens.
Of the 262 non-thinking outputs of Qwen3.5-9B on a screen of 131 problems (two samples each on 40 AIME 2020--26, 51 HMMT 2025--26,
and 40 MATH level-5 problems), 35 (13.4\%) contain a thinking trace that the model closes before it writes its answer. On the 40
AIME 2020--26 problems of that screen, which were also run on Qwen3.6-27B and gpt-oss-20b (one thinking sample against two
non-thinking samples per problem), thinking raises accuracy by 7.5 points on the 9B and on the 27B, and by 39 points on gpt-oss-20b.

\paragraph{Qwen3.5-4B.} The items are 875 AIME problems, screened with two non-thinking samples
and one thinking sample; the non-thinking mode answers 74\% correctly per sample. The 51 problems that both non-thinking samples
failed and thinking solved are the rescue items: 17 for development, on which a scan chose the 25-vector J-space component at layer 13 ($f = 1.6$, 9 steps), and 34 for confirmation, with 30 guard items. On the confirmation items, two seeds, it solves 0.574 of
rescue items against 0.485 without steering ($+0.088$ [$-0.059$, $+0.235$], $p = .33$), 0.515 for a random
direction of the same norm ($+0.059$, Holm $p = .55$), and 0.309 for random J-lens vectors ($+0.265$ [$+0.118$,
$+0.412$], Holm $p = .008$); guard accuracy is unchanged. Because the labels use two non-thinking samples, the unsteered model solves about half of the rescue items on fresh seeds. Non-thinking answers on the rescue items have a median length of 7{,}640 tokens.

\paragraph{Qwen3.6-27B.} The rescue items are 32 problems that the model failed on all four non-thinking samples and solved
with thinking, with 16 guard items, two seeds.
An exploratory sweep wrote the contrast at layers 27, 32, 55, 62, and 63 ($f = 0.4$, 9 steps), built either over the whole reasoning
span or over its first 32 tokens. Against 0.156 without steering, the best of the seven
writes changes rescue accuracy by $+4.7$ points [$-4.7$, $+14.1$] ($p = .50$); none beats its random direction of the same norm by more than 6.3 points, and guard accuracy is unchanged. Non-thinking answers on the rescue items have a median length of 6{,}973 tokens.

\subsection{Gemma-4-12B-it}
\label{app:gemma}
The direction is the mean difference between thinking and non-thinking states on the five everyday questions of
\cref{app:broad} (one sample per mode, first 32 steps; one question whose non-thinking answer is shorter than 32 tokens is
skipped), with the five largest-magnitude dimensions of the non-thinking states
zeroed; the write is $f$ times the median non-thinking state norm at that layer, computed with the same five dimensions zeroed.
This rule was fixed on September 29, 2026, in the first Gemma experiment, before any steered generation, after a diagnostic found that the five largest dimensions of the thinking/non-thinking contrast carried 51\% and 58\% of its squared norm at layers 20 and 32 (10--14\% on Qwen3-14B). The
development sweep and the confirmation below use the same rule.
A two-round development sweep on 19 items (one seed per round) chose layer
19, $f=1.6$, 9 steps. The confirmation items come from a new screen of 560 problems on
which Gemma had never been steered: 68 failed all four non-thinking samples and were solved by one thinking sample. Each write and baseline ran three fresh seeds to
a 65{,}536-token cap, and a cap hit counts as wrong. The 68 items, the write (layer 19, $f = 1.6$, 9 steps, with the masking rule), its unsteered and random-direction baselines, the seeds, the cap, the evaluation rule (\cref{sec:breadth}), and the pooled test with the 8 earlier items below were fixed in writing on October 19, 2026, before the run. The write reaches 32.8\% against 21.6\% unsteered ($+11.3$ points [$+2.5$, $+19.6$], $p=.017$) and 21.1\% for the random
direction ($+11.8$ points, $p=.002$), meeting the rule by 1.3 points. An earlier confirmation of the same setting on 8 items (five screened with two non-thinking samples), run with the development sweep, points the same way ($+8.3$ points, $p = .75$); pooled with the 68 items it gives $+11.0$ points [$+3.1$, $+18.9$] ($p = .012$). The median generated length rises from about 3{,}200 to
about 5{,}800 tokens. A hand check of 20 rescued answers found every final answer equal to the reference; 15 follow a derivation, and 5 reach it
without one. An earlier write of a different contrast (built over the whole
reasoning span, at layer 20) did not replicate on 27 items screened with two non-thinking samples ($-7.4$ points [$-18.5$, $+3.7$], $p=.29$, pooled over its first run and two repeats).

\subsection{Cost, unselected benchmarks, AIME, and OlympiadBench}
\label{app:unselected}
\label{app:olympiad}

\paragraph{Unselected benchmarks.} The Qwen3-8B write, unchanged, on the 1{,}500 unselected items (one seed) gives 0.876 vs.\ 0.846 unsteered ($+0.030$ [0.012,
0.049]), with gains on MATH ($+0.070$) and MMLU-Pro ($+0.100$) and none on BBH, ARC, or GSM8K, at a mean of 1{,}209 generated tokens.
In a separate two-seed run on the same items (\cref{tab:itemsets}), a 1{,}024-token
thinking budget reaches 0.892 at a mean of 1{,}089 tokens, and a contrast write over the first decoding steps gives 0.893 vs.\ 0.857
($p < 10^{-4}$). The Qwen3-14B write, unchanged, on 750 of these items (one seed) gives 0.913 against 0.875 unsteered ($+0.039$ [0.017, 0.060], $p < 10^{-3}$); a hand check of 50 scored 14B outputs found every score correct.

\paragraph{AIME.} The 140 AIME problems (1983--2026) were chosen for a different model: 110 are labeled hard
because that model failed them twice without thinking, 30 guard. On the hard problems, the unchanged writes gain $+0.127$ [0.064, 0.195] on Qwen3-8B (2 seeds; a second run with 2 fresh seeds: $+0.136$), $+0.173$ [0.100, 0.245] on Qwen3-14B (one seed), and $+0.055$ [0.018, 0.095] on Qwen3-4B (2 seeds); under the whole-output rule, the 8B and 4B gains are $+0.059$ and $+0.014$. On the 41 hard problems from 2020--26, the two Qwen3-8B runs solve 10 and 16 of 82 attempts
against 4 and 2 unsteered; Qwen3-4B, whose thinking solves only 19.5\% of them, solves 2 of 82 with and without the write.

\paragraph{OlympiadBench, Qwen3-14B.} A first run used one seed: the write solves 79.6\% against 63.5\% unsteered ($+16.0$ points [$+11.3$, $+21.0$]; 73 gained, 15 lost). It beats a random write of the same size by 28.7 points [$+23.2$, $+34.5$]. On the 120-problem
subsample run with thinking on, the write's 76.7\% against thinking's 81.7\% is $-5.0$ points [$-11.7$, $+0.8$]. The scorer drops a closing
brace left after \verb|\text{FINAL ANSWER: } N|; without this, 4 non-thinking and 7
thinking answers, and no steered answer, would be scored wrong. The dataset release we used has no year or source field, so a year-by-year split against the training cutoff is unavailable,
and neither this run nor the other runs on these problems (below) can separate steering gains from possible memorization. Of 20 audited gains, 16 are genuine; the 15 losses were not audited.

\paragraph{OlympiadBench, Qwen3-14B, pre-specified rerun.} A further run on the same 362 problems fixed its arms, its primary test, and its analysis in writing before it ran; it uses three fresh seeds and one engine, so no output passes through the hand-off. Besides unsteered generation, the $\dJ$ write, and thinking, the arms are the contrast write at layer 17 at the dose chosen on development items ($f = 0.8$), three fixed draws of equal-norm random J-lens vectors, and thinking cut at 3{,}072 thinking tokens and followed by a forced answer (\cref{tab:ob14b}). The primary test holds: the write solves 80.8\% against 60.9\% unsteered ($+19.9$ points [$+16.1$, $+23.7$], $p < 10^{-4}$). The write does not differ from the contrast write ($-0.7$ [$-2.5$, $+1.0$]), trails thinking by 3.5 points [1.7, 5.2], and leads thinking cut at 3{,}072 tokens by 6.5 points [4.1, 9.0] while generating more tokens on average; under the whole-output rule the last two differences are $-0.3$ [$-2.5$, $+1.8$] and $+1.2$ [$-1.2$, $+3.6$]. A language model, blind to arm and to the scorer's verdict, read the last 1{,}000 characters of both outputs of the 91 first-seed problems on which the write and unsteered generation differ: all 91 answers scored correct are correct, and 5 outputs scored wrong (4 unsteered, 1 steered) give the right final answer after a loop that the loop rule excludes.

\begin{table}[!htbp]
\centering
\small
\caption{Pre-specified Qwen3-14B run on the 362 OlympiadBench problems (three fresh seeds). Acc.: accuracy (\%); Whole: under the whole-output rule; Line: under a matcher that requires the final-answer line. Median, Mean: generated tokens. Loops: share of outputs (\%) that the loop rule marks.}
\label{tab:ob14b}
\begin{tabular}{lrrrrrr}
\toprule
& Acc. & Whole & Line & Median & Mean & Loops \\
\midrule
Unsteered & 60.9 & 60.2 & 57.5 & 768 & 1{,}507 & 4.6 \\
$\dJ$ write & 80.8 & 74.2 & 78.5 & 3{,}251 & 5{,}441 & 4.1 \\
Contrast write & 81.5 & 74.2 & 77.6 & 3{,}623 & 5{,}690 & 3.6 \\
Random J-lens vectors (1) & 11.3 & 10.8 & 10.9 & 4{,}096 & 4{,}180 & 83.2 \\
Random J-lens vectors (2) & 31.3 & 31.1 & 30.8 & 2{,}087 & 5{,}282 & 43.8 \\
Random J-lens vectors (3) & 46.5 & 45.5 & 46.5 & 1{,}140 & 4{,}301 & 30.6 \\
Thinking, cut at 3{,}072 & 74.2 & 73.0 & 66.9 & 3{,}287 & 3{,}422 & 1.6 \\
Thinking & 84.3 & 74.5 & 59.5 & 5{,}122 & 7{,}900 & 3.1 \\
\bottomrule
\end{tabular}
\end{table}

\paragraph{OlympiadBench, Qwen3-8B.} The confirmed Qwen3-8B write was run on the same 362 problems
with two seeds and the hand-off of \cref{app:details}. Scored as the Qwen3-14B run, the write solves 70.7\% against 56.5\% unsteered ($+14.2$ points [$+10.1$, $+18.4$]; Holm $p < 10^{-4}$).
Of 20 hand-checked correct steered answers on problems where the write gains, 19 derive the answer in the
trace; two problems count as gains because an unsteered
output was stopped before answering.

\paragraph{OlympiadBench, Qwen3-8B, pre-specified rerun.} A further run on the same 362 problems fixed its arms, three primary tests, and analysis in writing before it ran; it uses three seeds new to these problems, the single vLLM engine of \cref{app:prespec}, so no output passes through the hand-off, and the scoring of the two-seed run (loop rule and closing-brace fix). Besides unsteered generation, the $\dJ$ write above, and thinking, the arms are the contrast write at layer 15 at its best dose ($f = 0.8$; \cref{app:dose}), the fixed opener of \cref{app:prespec}, three independent draws of equal-norm random J-lens vectors, each drawn per item, and thinking cut at 2{,}048 or 4{,}096 thinking tokens and then forced to answer (\cref{tab:ob8b}). The primary tests compare the write with unsteered generation, the fixed opener, and the contrast write, Holm-corrected over the three; the other comparisons below were fixed beside them.

\begin{table}[!htbp]
\centering
\small
\caption{Pre-specified Qwen3-8B rerun on the 362 OlympiadBench problems (three fresh seeds). Acc.: accuracy (\%) under the scorer fixed before the run; Whole: under the whole-output rule; Line: under a matcher that requires the final-answer line. Median, Mean: generated tokens. Loops: share of outputs (\%) that the loop rule marks.}
\label{tab:ob8b}
\begin{tabular}{lrrrrrr}
\toprule
& Acc. & Whole & Line & Median & Mean & Loops \\
\midrule
Unsteered & 58.5 & 56.9 & 57.1 & 744 & 1{,}476 & 5.1 \\
$\dJ$ write & 70.1 & 63.4 & 25.8 & 3{,}722 & 5{,}645 & 7.5 \\
Contrast write & 71.5 & 64.1 & 21.0 & 4{,}066 & 6{,}108 & 5.7 \\
Fixed opener & 67.9 & 63.4 & 52.9 & 1{,}459 & 3{,}373 & 8.5 \\
Random J-lens vectors (1) & 41.9 & 40.9 & 39.5 & 539 & 1{,}902 & 28.5 \\
Random J-lens vectors (2) & 43.9 & 42.8 & 40.1 & 554 & 1{,}950 & 23.7 \\
Random J-lens vectors (3) & 41.9 & 40.4 & 37.8 & 542 & 1{,}678 & 25.0 \\
Thinking, cut at 2{,}048 & 68.0 & 66.9 & 32.7 & 2{,}705 & 2{,}802 & 3.8 \\
Thinking, cut at 4{,}096 & 72.1 & 69.8 & 14.8 & 4{,}622 & 4{,}126 & 2.9 \\
Thinking & 81.4 & 69.5 & 3.8 & 5{,}506 & 8{,}442 & 5.0 \\
\bottomrule
\end{tabular}
\end{table}

\paragraph{Primary tests.} Under the scorer fixed before the run, the write solves 70.1\% against 58.5\% unsteered ($+11.6$ points [$+7.7$, $+15.6$], Holm $p < 10^{-4}$), and this test holds. The other two do not: against the fixed opener (67.9\%) the write's difference is $+2.2$ [$-0.6$, $+5.1$] (Holm $p = 0.30$), and against the contrast write (71.5\%) it is $-1.4$ [$-4.0$, $+1.2$] (Holm $p = 0.33$). The three verdicts are the same without the closing-brace fix and under exact integer matching.

\paragraph{Further comparisons fixed before the run.} The write beats each of the three random draws ($p < 10^{-4}$ each). Against thinking cut at 2{,}048 and 4{,}096 tokens, the write's differences are $+2.1$ [$-1.1$, $+5.4$] ($p = 0.23$) and $-2.0$ [$-5.0$, $+0.9$] ($p = 0.20$), and it generates more tokens on average. A matcher that requires the final-answer line reverses the order of the arms, because steered and thinking outputs often give their answer without that line (\cref{tab:ob8b}).

\paragraph{Audit and a reader chosen after the run.} Outputs were read by a language model, blind to arm and to the scorer's verdict: 20 claimed wins in each direction of each primary test, all 120 of which read as correct, and both outputs of every problem on which the write and unsteered generation differ in the first seed (98 problems) and of 40 of the 68 problems on which the write and the fixed opener differ, where 18 distinct outputs that the scorer marks wrong give the correct answer on the line after a plain ``Final Answer'' heading. The lenient reader of \cref{app:details}, applied after the run to all 10{,}860 outputs, moves 125 from wrong to correct, none from unsteered generation or the three thinking arms, and agrees with the readers on all 343 audited outputs with a decided reading; under it the write solves 75.4\%, the contrast write 76.4\%, and the fixed opener 68.9\%, and the three primary differences are $+16.9$ [$+13.4$, $+20.5$], $+6.5$ [$+4.1$, $+9.0$] (Holm $p < 10^{-4}$ for both), and $-1.0$ [$-2.9$, $+1.0$] (Holm $p = 0.37$).

\end{document}